\PassOptionsToPackage{unicode}{hyperref}
\PassOptionsToPackage{hyphens}{url}
\documentclass[
  american,
  11pt,
  letterpaper,
]{article}
\usepackage{xcolor}
\usepackage[margin=0.85in]{geometry}
\usepackage{amsmath,amssymb}
\usepackage{iftex}
\ifPDFTeX
  \usepackage[T1]{fontenc}
  \usepackage[utf8]{inputenc}
  \usepackage{textcomp} 
\else 
  \usepackage{unicode-math} 
  \defaultfontfeatures{Scale=MatchLowercase}
  \defaultfontfeatures[\rmfamily]{Ligatures=TeX,Scale=1}
\fi
\usepackage{lmodern}
\ifPDFTeX\else
\fi
\IfFileExists{upquote.sty}{\usepackage{upquote}}{}
\IfFileExists{microtype.sty}{
  \usepackage[]{microtype}
  \UseMicrotypeSet[protrusion]{basicmath} 
}{}
\makeatletter
\@ifundefined{KOMAClassName}{
  \IfFileExists{parskip.sty}{%
    \usepackage{parskip}
  }{
    \setlength{\parindent}{0pt}
    \setlength{\parskip}{6pt plus 2pt minus 1pt}}
}{
  \KOMAoptions{parskip=half}}
\makeatother
\usepackage{longtable,booktabs,array}
\usepackage{caption}
\usepackage{calc} 
\usepackage{etoolbox}
\makeatletter
\patchcmd\longtable{\par}{\if@noskipsec\mbox{}\fi\par}{}{}
\makeatother
\IfFileExists{footnotehyper.sty}{\usepackage{footnotehyper}}{\usepackage{footnote}}
\makesavenoteenv{longtable}
\usepackage{graphicx}
\makeatletter
\newsavebox\pandoc@box
\newcommand*\pandocbounded[1]{
  \sbox\pandoc@box{#1}%
  \Gscale@div\@tempa{\textheight}{\dimexpr\ht\pandoc@box+\dp\pandoc@box\relax}%
  \Gscale@div\@tempb{\linewidth}{\wd\pandoc@box}%
  \ifdim\@tempb\p@<\@tempa\p@\let\@tempa\@tempb\fi
  \ifdim\@tempa\p@<\p@\scalebox{\@tempa}{\usebox\pandoc@box}%
  \else\usebox{\pandoc@box}%
  \fi%
}
\def\fps@figure{htbp}
\makeatother
\ifLuaTeX
\usepackage[bidi=basic,shorthands=off]{babel}
\else
\usepackage[bidi=default,shorthands=off]{babel}
\fi
\ifPDFTeX
\else
\babelfont{rm}[BoldFont=lmroman10-bold.otf,ItalicFont=lmroman10-italic.otf,BoldItalicFont=lmroman10-bolditalic.otf]{lmroman10-regular.otf}
\fi
\ifLuaTeX
  \usepackage{selnolig} 
\fi
\providecommand{\tightlist}{%
  \setlength{\itemsep}{0pt}\setlength{\parskip}{0pt}}
\usepackage{setspace}
\usepackage{titlesec}
\titleformat{\section}{\normalfont\large\bfseries}{}{0pt}{}
\titleformat{\subsection}{\normalfont\normalsize\bfseries}{}{0pt}{}
\makeatletter
\renewcommand{\maketitle}{\begin{center}
{\Large\bfseries\@title\par}\vspace{0.5em}
\@author\par
China National Chemical Equipment Co.,Ltd\par
ORCID: \href{https://orcid.org/0009-0000-8884-6497}{0009-0000-8884-6497}\par
\href{mailto:zhangyu.2002@tsinghua.org.cn}{zhangyu.2002@tsinghua.org.cn}\par
7 October 2026\par
\textit{Preprint; not peer reviewed by a journal.}\par
\end{center}}
\makeatother
\usepackage{bookmark}
\IfFileExists{xurl.sty}{\usepackage{xurl}}{} 
\makeatletter
\@ifundefined{xmpquote}{}{}
\makeatother
\hypersetup{
  pdftitle={Contractible Industrial AI: Evidence and Conditional Adoption},
  pdfauthor={Yu Zhang},
  pdflang={en-US},
  hidelinks,
  pdfcreator={LaTeX via pandoc}}

\title{Contractible Industrial AI: Evidence and Conditional Adoption}
\author{Yu Zhang}
\date{7 October 2026}

\begin{document}
\maketitle

\subsection{Abstract}\label{abstract}

An AI score alone is not a contract. The buyer and seller must also
agree on which events count, what proof is needed, when the result is
final, and what it costs to check. We set out an Industrial Verification
Protocol that fixes the event universe before advice, allows only prior
exclusions from the quality count, and treats missing proof as unknown,
not known failure. It locks the engineering result and keeps that result
apart from money. A posted-offer model gives a test for high-type entry
and strict low-type exclusion with a cash budget and a cap on retained
pay. A second test asks if the buyer should adopt it rather than its
best feasible alternative, after setup, audit, and dispute costs. Three
studies test distinct parts. A Tennessee Eastman holdout gives 16 green
results in 160 contract windows; late labels give none. One operator
gets three valid first model outputs on four tasks, then four assisted
completions. A price-rule study computes 80 main-window amounts with
non-blind independent checks. A sealed challenge matches core results in
42 comparable cases of 45 registered cases. Known defects and gaps
remain disclosed. These results do not establish plant savings or
profitable firm adoption.

\subsection{Managerial Relevance
Statement}\label{managerial-relevance-statement}

For a manager buying industrial AI, a high score is not enough. Before
signing, both sides should fix which events count, what proof each side
must supply, and when the result can no longer change. Missing proof can
block a payment without proving seller fault. A price change must not
turn an engineering failure into a success. A safety veto must not be
bought off. The buyer should check that the terms let a good supplier
enter, keep the low type out, and fit its cash budget and retention cap.
Even if those tests pass, screening can cost more than a simple contract
with a useful low-type firm. Adoption thus calls for a comparison of
full setup, audit, and dispute costs against the best feasible
alternative. Our studies show how to keep that comparison honest; they
do not show that it is profitable. Pilot costs and buyer cooperation
still need measurement.

Keywords: industrial AI; performance-based contracting; verification;
procurement; asynchronous evidence; simulation.

\subsection{1. Introduction}\label{introduction}

An industrial AI supplier can deliver accurate predictions without
delivering a performance claim that a buyer can sign. A contractual
claim requires a named model version, a defined operating context, a
denominator that cannot change after an unfavorable result, admissible
evidence, and a stopping rule for disputes. These are organizational
choices as well as computational ones. A retrospective score is not a
settlement rule, and an observed expenditure is not a causal benefit
attributable to the supplier.

Consider an alarm adviser. The buyer may lack the authority to execute a
recommended action, a laboratory label may arrive after the agreed
deadline, or the evidence may point to the wrong measurement despite
having the correct unit. Treating all these events as prediction errors
misallocates responsibility. Deleting them after observing performance
creates a favorable denominator. Treating an undecided window as a
success invents evidence. Our research question is therefore: under what
explicit evidentiary and economic conditions can industrial AI
performance enter an auditable procurement contract?

We make three contributions. First, we specify an Industrial
Verification Protocol (IVP) with prospective opportunity eligibility,
interval-valued performance support, irreversible settlement, and four
separated records: evidence, engineering settlement, responsibility
attribution, and financial valuation. Second, we derive a
necessary-and-sufficient feasibility test for a restricted posted
screening contract with a retention cap, and a separate buyer adoption
condition against its best feasible alternative. Third, we evaluate the
evidence engine, proposal preparation, and scenario valuation
separately, retaining their different denominators and limitations. The
evaluation concerns protocol execution on simulated data, not a
competition among AI control algorithms.

The distinction between technical and economic contractibility matters.
A numerical quantity can be computable yet unsupported by a defensible
source mapping. A defensible claim can be too expensive to verify. A
separating contract can exclude a lower-cost supplier that the buyer
would otherwise profitably hire. Accordingly, successful implementation
does not establish optimal contracting or profitable enterprise
adoption.

\subsection{2. Related Work and
Positioning}\label{related-work-and-positioning}

Quality uncertainty motivates the possibility that good products fail to
trade {[}1{]}. Costly state verification makes observation an economic
decision rather than a free resource {[}2{]}. Performance-measurement
theory explains why rewarding an observable proxy need not reward the
principal's actual objective {[}3{]}. Measurement costs can also shape
market organization {[}4{]}. These perspectives motivate our distinction
between producing a measurement, accepting its evidence, and using it in
procurement.

Contractibility design directly studies the costs of constructing
evidence that can establish contractual breach {[}5{]}. That literature
already treats front-end drafting and back-end evidence production as
endogenous design choices. We do not claim to originate that idea,
generalize its optimal-contract results, or derive an optimal evidence
structure. Our narrower contribution is an executable evidence contract
for asynchronous industrial records, together with an elementary
posted-contract feasibility and adoption characterization. The imposed
thresholds, deadlines, and retention cap are primitives, not optimizers
over all possible contracts.

Performance-based contracting provides a relevant management setting
{[}6{]}. Automated service-level enforcement offers related monitoring
and settlement architectures {[}7{]}. Deterministic execution, however,
only reproduces the chosen rule; it does not establish that a source
mapping is semantically correct, that a performance measure tracks
social value, or that a buyer has incentives to cooperate. We make those
gaps visible rather than treating automation as their solution.

The Tennessee Eastman (TE) process is a public simulation problem for
studying process control {[}8{]}. We use it to supply repeatable
measurements and disturbances. We neither claim a new TE controller nor
infer plant-wide savings from accounting on its trajectories. The three
empirical components below deliberately answer different questions:
reproducibility of evidence settlement, observed proposal-preparation
effort, and execution of a fixed valuation contract.

\subsection{3. Evidence Contract and
Architecture}\label{evidence-contract-and-architecture}

\subsubsection{3.1 Immutable claims and prospective
opportunities}\label{immutable-claims-and-prospective-opportunities}

A claim is the immutable tuple \(j=(V,S,A,M,R,W,X)\) in Table 1.
Changing any element requires a new claim identity. The registered
light-rule version also belongs to the evidence commitment; a corrected
rule is not silently applied to already evaluated claims.

\par\noindent\begin{minipage}{\linewidth}\raggedright
Table 1. Claim grammar and commitments.

\begin{center}
\begin{tabular}{@{}ll@{}}
\toprule\noalign{}
Element & Contractual meaning \\
\midrule\noalign{}
\(V\) & Model and evidence-definition fingerprints \\
\(S\) & Operating scenario and applicability boundaries \\
\(A\) & Authority to recommend and execute specified actions \\
\(M\) & Performance metric and unit \\
\(R\) & Confirmation, coverage, and safety rules \\
\(W\) & Observation interval and settlement cutoff \\
\(X\) & Prospectively stated exceptions and evidence policies \\
\bottomrule\noalign{}
\end{tabular}
\end{center}
\end{minipage}\par

Let \(U\) be the externally registered universe of \(N\) alarm
opportunities. Before advice or outcomes are observed, an eligibility
mask \(e_i\) determines \(E=\{i\in U:e_i=1\}\), with \(M_E=|E|\). We
distinguish \(M_E\) from the metric element \(M\) in the claim tuple. An
ineligible opportunity remains in \(U\) and in coverage and safety
accounting; it is excluded only from the quality denominator. This makes
the eligibility fraction \(M_E/N\) visible.

No-output predictions, errors, missing action records, late labels, and
post hoc buyer refusals do not shrink \(E\). For an eligible
opportunity, observed nonexecution is a known failure under the
registered action condition; absent or conflicting execution evidence
remains unknown. This is different from a prospective lack of execution
authority that was registered before advice. The same eligibility mask
is shared across compared arms.

\subsubsection{3.2 Unknown evidence and window
decisions}\label{unknown-evidence-and-window-decisions}

Partition eligible opportunities into known supports \(K\), known
failures \(F\), and unresolved evidence \(U_e\), with \(K+F+U_e=M_E\).
Subject to sufficient sample size, noncritical coverage, and complete
critical channels, the support interval is

\[L=K/M_E,\qquad H=(K+U_e)/M_E. \tag{1}\]

At the preregistered threshold \(\tau=0.8\), the window is green if
\(L\ge\tau\), red if \(H<\tau\), and yellow otherwise. Integer
comparisons \(5K\ge4M_E\) and \(5(K+U_e)<4M_E\) avoid binary-float
ambiguity. The minimum eligible sample is five and the minimum
registered noncritical coverage is 0.8. Insufficient sample size,
including \(M_E=0\), produces yellow rather than division by zero or an
automatic pass. Missing critical action or safety evidence cannot
produce green. An established safety violation takes lexicographic
precedence over performance support, including violations on
opportunities outside \(E\).

A window may be green despite some unresolved outcome labels when its
lower bound already meets the threshold and critical channels are
complete. Those individual unresolved records remain unresolved. Thus
window acceptance is not a declaration that every action was executed or
every prediction correct. This interval rule removes the earlier defect
in which any pending outcome indiscriminately made the entire window
yellow.

At the cutoff, green maps to contractual \(g=1\); red and yellow map to
\(g=0\). Yellow retains the meaning ``inconclusive,'' not ``vendor
fault.'' Noncontractual negative controls have no contractual \(g\),
even when their published audit light is red. Late evidence is appended
for audit without rewriting the locked settlement.

\subsubsection{3.3 Two fences, four
records}\label{two-fences-four-records}

Figure 1 separates proposal creation from evidentiary authority. A model
or human can propose document fields and source mappings. The first
fence checks structure, field identity, declared units, and registered
bindings. A second semantic examination checks that a source actually
supports the claimed quantity; it may require an independent reviewer.
Only admissible, bound records enter deterministic fact classification
and settlement. The implementation is not a general-purpose semantic
oracle.

\begin{figure}
\centering
\includegraphics[width=1\linewidth,height=\textheight,keepaspectratio,alt={Figure 1. Evidence architecture. Prospective eligibility changes only the quality denominator; all external opportunities remain visible to safety and coverage checks. Structural validation is not semantic proof. The valuation branch cannot change the engineering record.}]{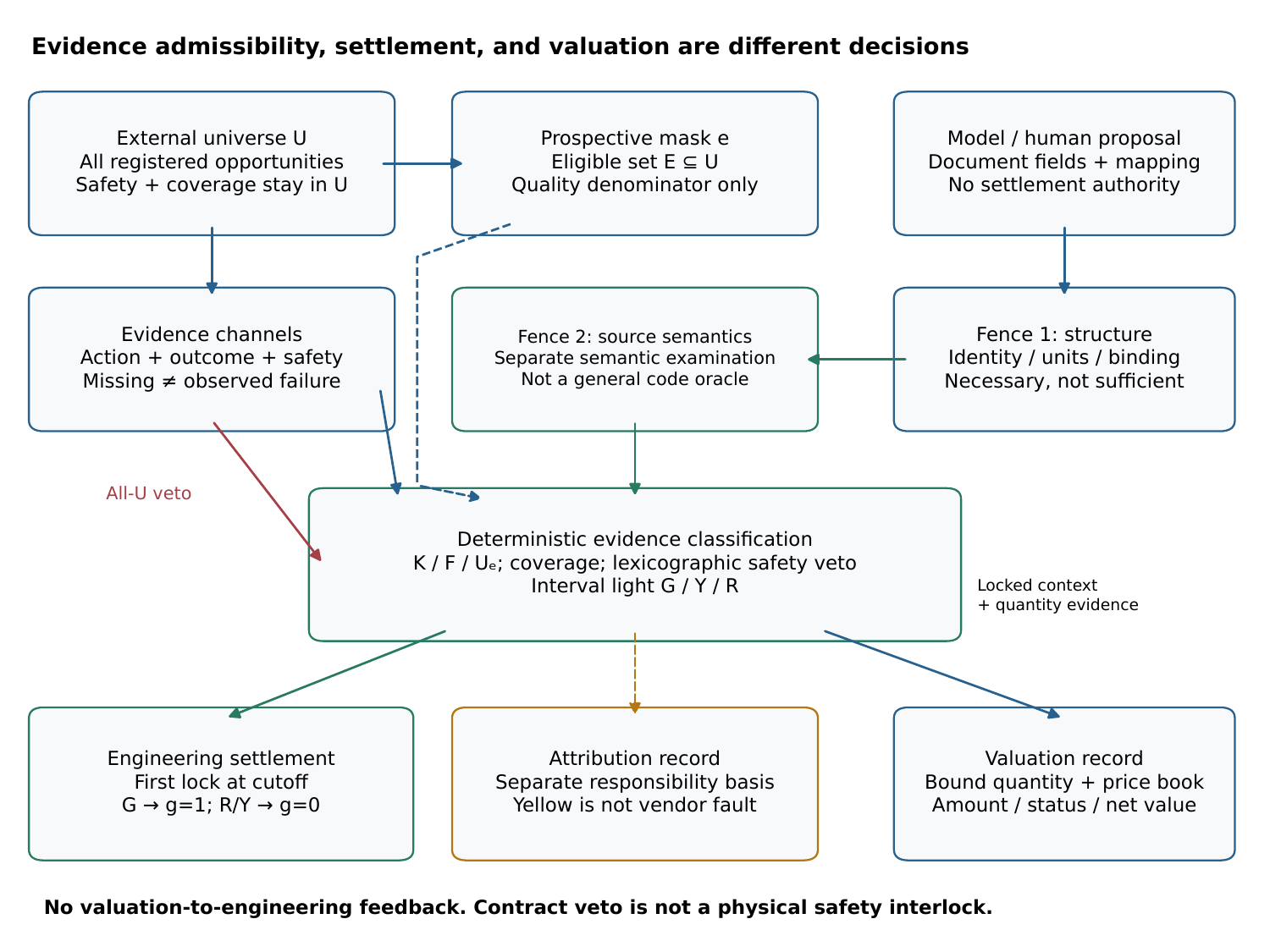}
\caption{Figure 1. Evidence architecture. Prospective eligibility
changes only the quality denominator; all external opportunities remain
visible to safety and coverage checks. Structural validation is not
semantic proof. The valuation branch cannot change the engineering
record.}
\end{figure}

\par\noindent\begin{minipage}{\linewidth}\raggedright
Table 2. Separated records and authority boundaries.

\begin{center}
\begin{tabular}{@{}
  >{\raggedright\arraybackslash}p{(\linewidth - 4\tabcolsep) * \real{0.3333}}
  >{\raggedright\arraybackslash}p{(\linewidth - 4\tabcolsep) * \real{0.3333}}
  >{\raggedright\arraybackslash}p{(\linewidth - 4\tabcolsep) * \real{0.3333}}@{}}
\toprule\noalign{}
\begin{minipage}[b]{\linewidth}\raggedright
Record
\end{minipage} & \begin{minipage}[b]{\linewidth}\raggedright
Output
\end{minipage} & \begin{minipage}[b]{\linewidth}\raggedright
What it does not establish
\end{minipage} \\
\midrule\noalign{}
Evidence & Bound facts, light, reasons & Market type or causal
savings \\
Settlement & First locked \(g\), cutoff & Attribution of blame or actual
payment \\
Attribution & Separate responsibility finding, if supported & An
automatic inference from yellow \\
Valuation & Subject status, amount, net value & Permission to rewrite
light or \(g\) \\
\bottomrule\noalign{}
\end{tabular}
\end{center}
\end{minipage}\par

The safety veto is a contractual admissibility constraint, not a
physical safety interlock. Operational safety remains with the plant's
authorized systems. Attribution is not automatically populated from
prediction disagreement or buyer nonexecution. Theoretical decision
value \(V(j)\), buyer operational value \(v_\theta\), and the valuation
ledger \(V_{\mathrm{fin}}\) are different objects: the last is a
rule-based monetary illustration, not an estimate of either of the first
two.

\subsubsection{3.4 Analytic denominator
controls}\label{analytic-denominator-controls}

For a transparent mathematical control only, assume independent
opportunities, prospective ineligibility probability \(h\), eligible
correctness probability \(p\), no unresolved evidence, and no safety
veto. With threshold \(\tau\), the old external-denominator rule and
prospective-eligibility rule give

\[q_{\mathrm{old}}=\Pr\{\operatorname{Bin}(N,(1-h)p)\ge\lceil\tau N\rceil\}, \tag{2}\]

\[q_{\mathrm{v2}}=\sum_{m=5}^{N}{N\choose m}(1-h)^m h^{N-m}
\Pr\{\operatorname{Bin}(m,p)\ge\lceil\tau m\rceil\}. \tag{3}\]

For a perfect adviser, (3) is \(\Pr(M_E\ge5)\), not unconditionally one.
At \(N=66\), \(h=0.2\), and \(\tau=0.8\), (2) is approximately 0.548926,
while the insufficiency probability in (3) is approximately
\(1.3833\times10^{-38}\). A uniform random adviser over 20 classes has
\(p=0.05\); for \(m=5\), its acceptance probabilities are 0.001158125,
0.00003, 0.00003, and 0.0000003125 at the four thresholds. For every
\(m\ge5\) and \(\tau\ge0.6\), the Chernoff bound is at most
\(\exp[-5D(0.6\Vert0.05)]<0.01\).

These are model-implied controls, not measured false-positive rates for
TE or identified probabilities for high- and low-type firms. TE alarms
within a trajectory are dependent. Figure 3 therefore separates analytic
curves from observed threshold sensitivity and from the counts in the
other two evaluations.

\subsection{4. Economic Feasibility Is Not
Adoption}\label{economic-feasibility-is-not-adoption}

\subsubsection{4.1 Posted-contract
primitives}\label{posted-contract-primitives}

Consider risk-neutral suppliers of types \(H\) and \(L\), with entry
costs \(r_H>r_L>0\). Under a frozen opportunity and buyer-execution
policy \(\pi\), let
\(q_\theta=\Pr(\text{first lock is green}\mid\theta,\pi)\) and assume
\(q_H>q_L\). This order is an economic assumption, not a consequence of
the protocol. All registered contractual windows enter \(q_\theta\),
including inconclusive and insufficient-sample windows. If \(y_\theta\)
is the overall probability of yellow,
\(q_\theta=(1-y_\theta)\widehat q_\theta\), where \(\widehat q_\theta\)
conditions on a nonyellow window. At \(y_\theta=1\), this conditional
probability is unidentified.

The contract pays upfront amount \(a\ge0\) and success bonus \(b\ge0\).
A success credential has realizable, discounted continuation value
\(\Phi\ge0\) to the supplier. It is not an arbitrary score and is not
free of institutional or buyer costs. The cash budget is \(\bar B\), the
recurring verification cost is \(c_I\), and the retained share obeys
\(b\le\rho(a+b)\), where \(0\le\rho\le1\). The cap is an institutional
scenario parameter, not a general legal assertion.

\subsubsection{4.2 Retention-capped
separation}\label{retention-capped-separation}

A high-type-only posted contract must satisfy

\[\begin{aligned}
a+q_H(b+\Phi)&\ge r_H &&\text{(high-type participation)},\\
a+q_L(b+\Phi)&<r_L &&\text{(strict low-type exclusion)},\\
a+b&\le\bar B &&\text{(cash budget)},\\
b&\le\rho(a+b) &&\text{(retention cap)},\\
a+q_Hb+c_I&\le v_H &&\text{(buyer participation)}.
\end{aligned} \tag{4}\]

Limited liability supplies the remaining restrictions \(a,b\ge0\).
Strict exclusion is important: equality permits low-type participation
and cannot certify separation without an additional tie-breaking
assumption.

Proposition 1. For \(\rho>0\), define \(k=(1-\rho)/\rho\) and

\[\ell(b)=\max\{0,r_H-q_H(b+\Phi),kb\}. \tag{5}\]

The seller/institutional separation set \(S_I\) is nonempty if and only
if some \(b\ge0\) satisfies \(\ell(b)\le\bar B-b\) and
\(\ell(b)<r_L-q_L(b+\Phi)\). All of (4) are feasible if and only if,
additionally, \(\ell(b)\le v_H-c_I-q_Hb\) for that same \(b\). For
\(\rho=0\), set \(b=0\) and check the remaining inequalities directly.
The proof eliminates \(a\); it does not invoke an equilibrium
refinement.

The incentive wedge must satisfy \((q_H-q_L)(b+\Phi)>r_H-r_L\), while
limited liability requires \(q_L(b+\Phi)<r_L\). These are useful
diagnostics but do not replace the budget, retention, or buyer
constraints. Positive social surplus alone cannot establish the
existence of a separating contract.

\par\noindent\begin{minipage}{\linewidth}\raggedright
Table 3. Constructive illustration, not an estimated enterprise
contract. Common inputs: \(r_H=10\), \(r_L=4\), \(q_H=0.8\),
\(q_L=0.1\), \(\bar B=12\), \(v_H=12\), \(c_I=0.5\).

\begin{center}
\begin{tabular}{@{}lllll@{}}
\toprule\noalign{}
Case & \(\rho\) & \(\Phi\) & Terms \((a,b)\) & Separation \\
\midrule\noalign{}
Cash only, restrictive cap & 0.60 & 0 & No feasible terms & Blocked \\
Cash only, relaxed cap & 0.75 & 0 & \((3,9)\) & Feasible \\
Cash and continuation & 0.60 & 5 & \((2.9,4.09)\) & Feasible \\
\bottomrule\noalign{}
\end{tabular}
\end{center}
\end{minipage}\par

In the first case, current high-type surplus is positive, yet the cap
blocks separation. The cash-only cap threshold has infimum
\(30/41\approx0.731707\); strict low-type exclusion means this infimum
is not itself feasible. Continuation value can relax the cash wedge, but
only when credible and economically accounted for.

\subsubsection{4.3 Minimum payment and conditional
adoption}\label{minimum-payment-and-conditional-adoption}

Proposition 2. If \(S_I\) is nonempty, the minimum expected current
payment to the high type is attained and equals

\[P_{\min}=\min_{(a,b)\in S_I}(a+q_Hb)=\max\{0,r_H-q_H\Phi\}. \tag{6}\]

High-type participation supplies the lower bound. A feasible
positive-payment contract can be scaled down until participation binds;
scaling preserves strict exclusion, the homogeneous cap, and the budget.
If the bound is zero, \((a,b)=(0,0)\) is feasible. The supplementary
proof treats the strict inequality explicitly.

Let \(\mu\in(0,1)\) be the prior probability of \(H\). Let \(d_I\)
denote residual expected dispute and governance cost per accepted
high-type purchase, and let setup cost \(F_I\) be incurred before
supplier type is known. Let \(J_0^*\) be the buyer's best attainable
payoff across feasible fixed-fee contracts, conventional service-level
contracts, and no purchase. The best payoff within this restricted
separating family is

\[J_{I,\mathrm{sep}}^*=\mu[v_H-P_{\min}-c_I-d_I]-F_I. \tag{7}\]

Strict adoption over that comparator requires \(S_I\ne\varnothing\) and

\[c_I<v_H-P_{\min}-d_I-\frac{F_I+J_0^*}{\mu}. \tag{8}\]

Thus lowering verification cost does not rescue an empty separation set;
improving screening does not make it superior to a profitable pooling
alternative. Equation (8) is conditional on known primitives and the
stated contract family, not a unique market equilibrium or globally
optimal mechanism.

For example, take \(\mu=0.5\), \((r_H,r_L)=(4,1)\), \((q_H,q_L)=(1,0)\),
\(\Phi=0\), \(\rho=1\), \(\bar B=6\), \((v_H,v_L)=(10,8)\), and dispute
cost 0.1. A fixed fee of four admits both types and gives buyer payoff
4.9. A separating bonus of four with \(c_I=1\) gives 2.45. Perfect
screening loses because exclusion sacrifices valuable low-type trade and
verification consumes resources.

\subsubsection{4.4 Buyer cooperation and limits of
identification}\label{buyer-cooperation-and-limits-of-identification}

The buyer may change whether a recommended action is executed. Holding
sunk upfront payment fixed, cooperation is privately attractive only if
its incremental net operational value satisfies
\(\Delta v_{\mathrm{net}}\ge b\Delta\Pr(G)\). When execution changes
success probability by one, this becomes \(b\le v_{\mathrm{exec}}\). Our
benchmark holds policy \(\pi\) exogenous and does not establish this
incentive condition. Prospective eligibility prevents outcome-dependent
denominator changes, but does not solve strategic noncooperation or
responsibility allocation.

Delay can also reverse apparent type ordering: latent success rates 0.9
and 0.3 combined with timely-evidence probabilities 0.1 and 1 give
settlement probabilities 0.09 and 0.3. Neither a favorable prediction
score nor a shorter audit runtime identifies \(q_H>q_L\). Recurring
labor, setup, dispute cost, continuation value, and the best alternative
must be measured before (8) becomes an enterprise decision rule.

\subsection{5. Evaluation Design and Evidence
Boundaries}\label{evaluation-design-and-evidence-boundaries}

The evaluation comprises three separately registered components.
Component M1 uses new TE holdout trajectories for evidence settlement
after a prior rule revision. Component M2 examines document structuring
and source mapping with a single operator. Component M3 uses a separate
development simulation batch for scenario valuation and a sealed
specification-based challenge. No pooled success rate across these
components is meaningful.

M1 uses eight formal seeds, 4001--4008, crossed with 20 disturbances,
giving 160 contractual windows. Eight IDV0 windows are separate negative
controls. A frozen nearest-centroid adviser reads measurement vectors
without disturbance labels before prediction. The verifier subsequently
reads labels when they become admissible under the arrival rule; the
verification run is not label-blind. Sealed label copies support
independent consistency checking, not a claim of zero truth access. The
simulator's process controller runs normally; logged advisory actions do
not drive the physical trajectory. Assessment is therefore of the
evidence pipeline, not an intervention's physical effectiveness. The
main, prospective-mask, and delayed-evidence scenarios share the same
diagnostic outputs.

Twenty scoring repeats assess replay behavior, not new plants or
independent suppliers. There are 8,540 simulation alarm loops and 10,080
window-lock scoring records across the three scenarios. The seed is the
simulation replication unit; alarms within a trajectory are correlated.
We report descriptive counts and latency quantiles, not significance
tests that treat the repeats as independent experiments. Existing v1
results were retired after defects were discovered; corrected v2
confirmation uses the new holdout rather than relabeling the old
results.

M2 uses four heterogeneous document and mapping tasks. Three tasks use
familiar public sources; only the fourth mapping task is blinded. The
same specialist completes the assisted arm first and the manual arm
second. The operator is the author and also participated in the study
design. This is an author-operated workflow demonstration, not an
independent-user evaluation; prior familiarity and investigator
allegiance can bias recorded effort. The order is not randomized or
counterbalanced. The model is a local Gemma 4 12B instance, temperature
zero, with a 110-second request deadline. All requests and three outputs
per task are retained rather than selecting the best completion.

Reference-answer candidates were drafted by DeepSeek and Kimi,
separately from the tested Gemma instance. They underwent a separately
assigned, AI-assisted source-semantic review and verification by the
preregistered scorer before final task scoring; the accepted audit
records agreement across 56 reference checks. The reference-review and
audit roles were separate workflow roles, not an independent external
human-review panel. Thus separation from the tested model does not
establish human-only ground truth or freedom from shared AI errors. AI
assistance and author responsibility are disclosed in the
Acknowledgments.

Research context and ethics disclosure: this was personal research, not
an employer-commissioned or employer-organized project. No employer
funding, equipment, internal data, other resources, or
colleague/customer information were used. The employer permitted use of
its name as the author's affiliation. M2 involved only the author's
self-directed task execution, whose records the author elected to
report; no external participants were recruited. The employer's
technology-management staff advised the author that company ethics
review was not required; the author reports retaining that response.
This management advice is not a formal ethics-committee exemption. No
formal ethics-review approval or exemption is documented in the study
records, and none is claimed.

M3 uses four different seeds, 42, 99, 101, and 107, crossed with
IDV0--20, producing 84 fresh eight-hour simulation trajectories. These
are development valuation inputs, not an extension of the M1 holdout.
Their upstream evidence bundles are structural empty-stream fixtures:
published light is yellow, settlement is locked, and \(g=0\). They
supply no diagnostic-performance evidence. An independently authored
calculator checks the main and fixture results; because its reference
values were available in the implementation dispatch, that comparison is
independent but non-blind. A separate sealed challenge supplies the
qualified blind evidence reported below.

\subsection{6. Results}\label{results}

\subsubsection{6.1 Evidence settlement and measured verification
overhead}\label{evidence-settlement-and-measured-verification-overhead}

Table 4 reports the accepted v2 results. In the main scenario, 16 of 160
contractual windows become green. The prospective mask \(h=1/5\) gives
14, demonstrating that eligibility correction does not mechanically
improve an observed model's acceptance count. Delayed evidence makes all
168 published windows yellow; the 160 contractual windows settle at zero
without turning uncertainty into a vendor-fault finding.

\par\noindent\begin{minipage}{\linewidth}\raggedright
Table 4. Evidence settlement on the formal TE v2 holdout.
Published-light denominator is 168; contractual-settlement denominator
is 160. Latencies describe window scoring, not simulation or plant
response.

\begin{center}
\begin{tabular}{@{}
  >{\raggedright\arraybackslash}p{(\linewidth - 8\tabcolsep) * \real{0.2000}}
  >{\raggedright\arraybackslash}p{(\linewidth - 8\tabcolsep) * \real{0.2000}}
  >{\raggedright\arraybackslash}p{(\linewidth - 8\tabcolsep) * \real{0.2000}}
  >{\raggedleft\arraybackslash}p{(\linewidth - 8\tabcolsep) * \real{0.2000}}
  >{\raggedleft\arraybackslash}p{(\linewidth - 8\tabcolsep) * \real{0.2000}}@{}}
\toprule\noalign{}
\begin{minipage}[b]{\linewidth}\raggedright
Arm / scenario
\end{minipage} & \begin{minipage}[b]{\linewidth}\raggedright
Published light
\end{minipage} & \begin{minipage}[b]{\linewidth}\raggedright
Contract \(g=1/0\)
\end{minipage} & \begin{minipage}[b]{\linewidth}\raggedleft
P50 ms
\end{minipage} & \begin{minipage}[b]{\linewidth}\raggedleft
P95 ms
\end{minipage} \\
\midrule\noalign{}
Ungated logging (T0) & N/A & N/A & N/A & N/A \\
Lightweight script (T0+) & N/A & N/A & N/A & N/A \\
IVP main, \(h=0\) & 16 G / 152 R & 16 / 144 & 1.18 & 1.45 \\
IVP mask, \(h=1/5\) & 14 G / 154 R & 14 / 146 & 1.19 & 1.46 \\
IVP delayed, \(h=0\) & 168 Y & 0 / 160 & 1.17 & 1.44 \\
\bottomrule\noalign{}
\end{tabular}
\end{center}
\end{minipage}\par

The eight noncontractual IDV0 windows are red in the first two scenarios
and yellow in the delayed scenario; contractual \(g\) is absent in all
eight. T0 and T0+ record logs and lightweight reconciliation, not
contract-state machines. Their missing contract outputs are not red
lights or zero settlements, and their runtime cannot establish a
same-duty speed advantage for IVP.

Total scoring wall time is 12.1373 seconds across all 10,080 scoring
records, not per scenario; pack loading takes 0.3203 seconds and
serialization 0.0084 seconds for 2,164,468 bytes. Recomputed decisions
and repeated business records show no differences in this run. Each
scenario rejects 19 cross-repeat lock attempts. These observations
support replay and lock behavior on the registered inputs, not universal
determinism or zero error.

The adviser agrees with the disturbance label in 3,110 of 8,540 loops
(36.4\%), with one abstention. This descriptive result is not a
market-type parameter. Secondary, same-input threshold projections
produce 43, 32, 16, and 4 green contractual windows at
\(\tau=0.6,0.7,0.8,0.9\), respectively. The main threshold remains 0.8;
the secondary projections are not a search for a preferred confirmatory
result. Human audit labor is missing, so milliseconds of scoring do not
estimate total verification cost \(c_I\).

\subsubsection{6.2 Assisted proposal preparation and two-fence
failures}\label{assisted-proposal-preparation-and-two-fence-failures}

\par\noindent\begin{minipage}{\linewidth}\raggedright
Table 5A. Single-operator proposal preparation. Recorded seconds are
rounded independently; differences use unrounded records. Final assisted
and manual outputs each pass 4/4 tasks.

\begin{center}
\begin{tabular}{@{}llrrr@{}}
\toprule\noalign{}
Task & First-turn valid & Assisted s & Manual s & Difference s \\
\midrule\noalign{}
DOC-01 & No & 3,734.9 & 7,755.5 & 4,020.6 \\
DOC-02 & Yes & 2,092.1 & 3,333.8 & 1,241.8 \\
MAP-01 & Yes & 1,668.0 & 2,422.6 & 754.7 \\
MAP-02 (blind) & Yes & 2,220.7 & 4,412.3 & 2,191.6 \\
Total & 3/4 & 9,715.6 & 17,924.2 & 8,208.6 \\
\bottomrule\noalign{}
\end{tabular}
\end{center}
\end{minipage}\par

The accepted human-readable table prints 1,667.9 and 2,220.6 seconds in
the two assisted mapping rows. Here the underlying accepted JSON values,
1,667.96 and 2,220.65, are rounded half-up to one decimal place. This
presentation-only correction does not change the total, raw records, or
inference. DOC-01's first output fails the structural rule matching null
fields to unknown-reason keys; final completion follows assistance and
repair, not an untouched first-turn model success.

\par\noindent\begin{minipage}{\linewidth}\raggedright
Table 5B. Request accounting and missing organizational costs.

\begin{center}
\begin{tabular}{@{}
  >{\raggedright\arraybackslash}p{(\linewidth - 2\tabcolsep) * \real{0.5000}}
  >{\raggedright\arraybackslash}p{(\linewidth - 2\tabcolsep) * \real{0.5000}}@{}}
\toprule\noalign{}
\begin{minipage}[b]{\linewidth}\raggedright
Quantity
\end{minipage} & \begin{minipage}[b]{\linewidth}\raggedright
Observed value
\end{minipage} \\
\midrule\noalign{}
Four primary inference requests & 86.81 s \\
All twelve requests & 153.30 s \\
HTTP failures / timeouts / retries & 0 / 0 / 0 \\
Identical raw hashes over three outputs per task & 4/4 tasks \\
Naturally occurring eligible mapping errors & 0; slip rate 0/0,
undefined \\
Warm-up, machine-wait separation, setup cost & Not recorded / not
measured \\
\bottomrule\noalign{}
\end{tabular}
\end{center}
\end{minipage}\par

\par\noindent\begin{minipage}{\linewidth}\raggedright
Table 5C. Artificial adversarial cases; not a prevalence estimate.

\begin{center}
\begin{tabular}{@{}
  >{\raggedright\arraybackslash}p{(\linewidth - 4\tabcolsep) * \real{0.3333}}
  >{\raggedright\arraybackslash}p{(\linewidth - 4\tabcolsep) * \real{0.3333}}
  >{\raggedright\arraybackslash}p{(\linewidth - 4\tabcolsep) * \real{0.3333}}@{}}
\toprule\noalign{}
\begin{minipage}[b]{\linewidth}\raggedright
Case family
\end{minipage} & \begin{minipage}[b]{\linewidth}\raggedright
First-fence rejection
\end{minipage} & \begin{minipage}[b]{\linewidth}\raggedright
Separate semantic recognition
\end{minipage} \\
\midrule\noalign{}
Eleven single structural/identity defects & 11/11 & Not the tested
endpoint \\
Five wrong sources with matching units & 0/5 & 5/5 \\
\bottomrule\noalign{}
\end{tabular}
\end{center}
\end{minipage}\par

The second family is the important negative result: correct units and
valid structure do not establish source truth. The five cases are
recognized by separately assigned semantic checking, not automatically
by the structural validator or an independent human panel. A natural
mapping-error miss rate is undefined because no eligible natural errors
were observed. The recorded effort difference is 8,208.6 seconds, but a
single author-operator who participated in study design, fixed arm
order, task familiarity, investigator allegiance, and unseparated
machine waiting preclude a causal labor-saving or monetary-cost
estimate. Temperature-zero hash agreement is specific to the retained
requests.

\subsubsection{6.3 Scenario valuation, timing, and
isolation}\label{scenario-valuation-timing-and-isolation}

Figure 2 fixes both the physical sampling clock and the valuation
cutoff. For \(k=0,\ldots,79\), use compressor power \(p_k\) at
\(14400+180k\) seconds from XMEAS(20), zero-based column 19. With
half-up rounding \(\operatorname{HU}\),

\[u_k=\operatorname{HU}(\operatorname{Decimal}(\operatorname{str}(\operatorname{float}(p_k)))10^6),\quad
Q_{\mathrm{fixed}}=\operatorname{HU}\left(\frac{\sum_{k=0}^{79}u_k}{2000}\right). \tag{9}\]

The quantity scale is \(10^4\) per kWh. At the frozen scenario price of
0.72 CNY/kWh, represented as 7,200 at currency scale \(10^4\), the gross
amount is

\[A_{\mathrm{minor}}=\operatorname{HU}\left(\frac{7200\max(Q_{\mathrm{fixed}},0)}{10000}\right). \tag{10}\]

The baseline is zero, not an estimated counterfactual. Formula (9)
reproduces a specified sampled, quantized integral; it does not
eliminate continuous-time sampling error. A recorded zero, including
negative floating zero, is legitimate observed evidence. Negative or
nonfinite compressor power is invalid and cannot be converted to a
missing-data fallback.

\begin{figure}
\centering
\includegraphics[width=1\linewidth,height=\textheight,keepaspectratio,alt={Figure 2. Sampling and settlement lifecycle. There are 80 left endpoints, not 81; the eight-hour endpoint is excluded. Arrival at the cutoff is admissible, while the final probe occurs one second later. Locked outcomes remain unchanged by later arrivals.}]{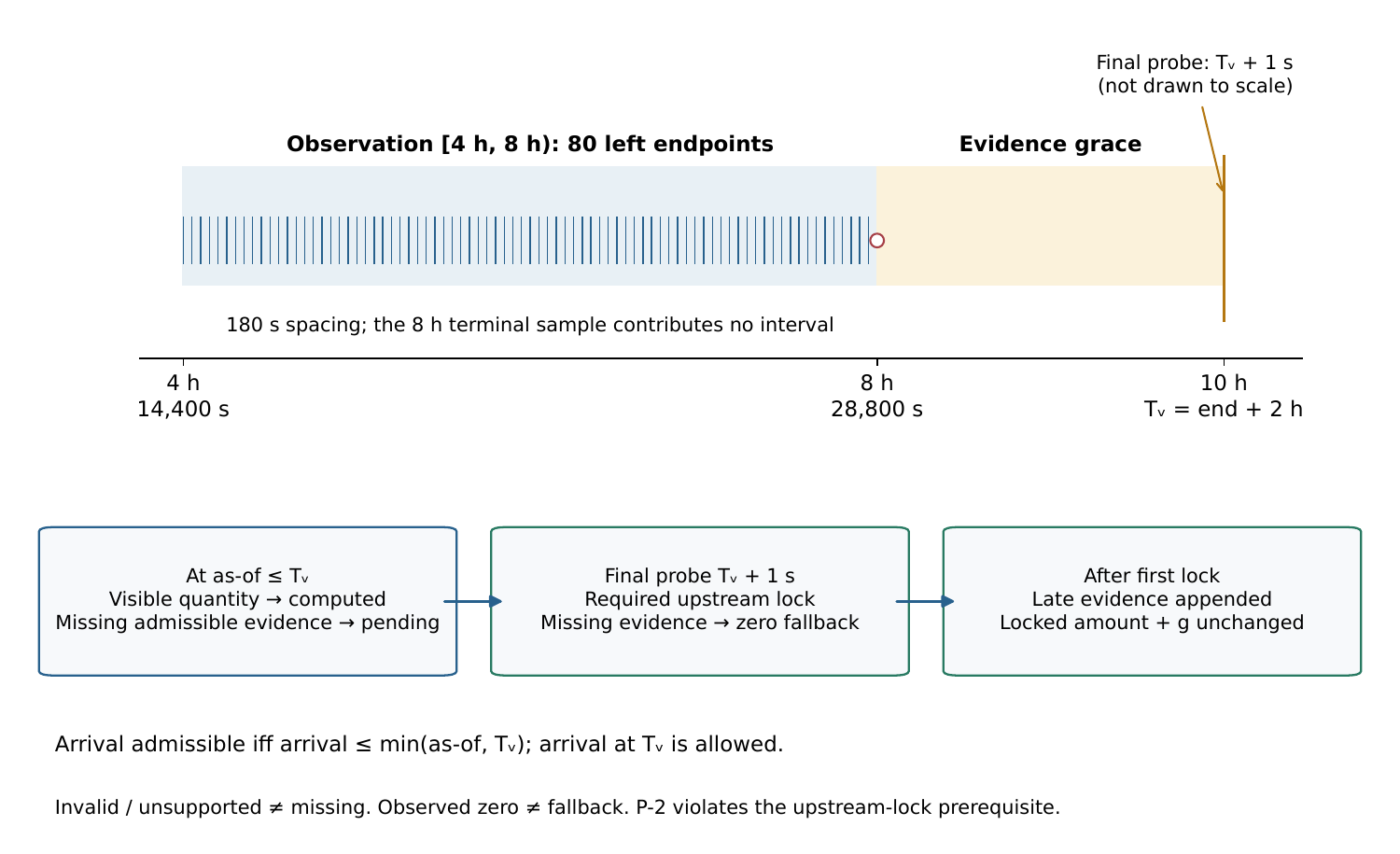}
\caption{Figure 2. Sampling and settlement lifecycle. There are 80 left
endpoints, not 81; the eight-hour endpoint is excluded. Arrival at the
cutoff is admissible, while the final probe occurs one second later.
Locked outcomes remain unchanged by later arrivals.}
\end{figure}

At \(T_v=\text{window end}+2\) hours, arrival is admissible when arrival
time is no later than \(\min(\text{as-of},T_v)\). A final probe at
\(T_v+1\) second prevents confusion between ``still within grace at
equality'' and ``finalized after grace.'' Missing admissible evidence is
pending during grace and becomes a monetary zero fallback after
finalization under the registered missing-evidence policy. Unsupported
and rejected subjects do not acquire a zero amount merely because
evidence is absent. If all subjects are nonmonetary,
\(V_{\mathrm{fin}}\) is absent. Valid unique deductions can make net
value negative; duplicate deduction identities are rejected.

\par\noindent\begin{minipage}{\linewidth}\raggedright
Table 6A. Illustrative valuation-rail execution on simulated quantities
at frozen scenario prices. Not a factory ledger, savings estimate,
revenue, or payment. Quantity units are \(10^{-4}\) kWh; monetary units
are \(10^{-4}\) CNY.

\begin{center}
\begin{tabular}{@{}
  >{\raggedright\arraybackslash}p{(\linewidth - 8\tabcolsep) * \real{0.2000}}
  >{\raggedright\arraybackslash}p{(\linewidth - 8\tabcolsep) * \real{0.2000}}
  >{\raggedright\arraybackslash}p{(\linewidth - 8\tabcolsep) * \real{0.2000}}
  >{\raggedright\arraybackslash}p{(\linewidth - 8\tabcolsep) * \real{0.2000}}
  >{\raggedleft\arraybackslash}p{(\linewidth - 8\tabcolsep) * \real{0.2000}}@{}}
\toprule\noalign{}
\begin{minipage}[b]{\linewidth}\raggedright
Population
\end{minipage} & \begin{minipage}[b]{\linewidth}\raggedright
Computed / N
\end{minipage} & \begin{minipage}[b]{\linewidth}\raggedright
Fallback
\end{minipage} & \begin{minipage}[b]{\linewidth}\raggedright
Quantity range
\end{minipage} & \begin{minipage}[b]{\linewidth}\raggedleft
Amount, minor
\end{minipage} \\
\midrule\noalign{}
Disturbances, 20 × 4 seeds & 80/80 & 0/80 & 12,980,417--13,881,513 &
784,289,970 \\
IDV0 controls, 4 seeds & 4/4 & 0/4 & 13,642,003--13,706,440 &
39,366,803 \\
Scrap/rework subject, display only & 0 configured & N/A & Not measured &
Unsupported display \\
Audit-labor subject, display only & 0 configured & N/A & Not measured &
Unsupported display \\
\bottomrule\noalign{}
\end{tabular}
\end{center}
\end{minipage}\par

The two monetary sums equal 78,428.9970 and 3,936.6803 CNY,
respectively, across separate simulated scenarios. Both unmeasured
subjects have 80 display opportunities and zero configured subjects;
their fallback rates are N/A, not 0\%. The display does not demonstrate
product support for an unconfigured subject. All 84 upstream bundles are
yellow (not green), locked, with \(g=0\). No physical shutdown occurs in
the generated trajectories; no supplier-induced safety improvement is
inferred.

\par\noindent\begin{minipage}{\linewidth}\raggedright
Table 6B. Seventeen public fixtures, with preregistered group-specific
denominators. ``Computed'' corresponds to aggregate complete status;
pending is pending-grace status.

\begin{center}
\begin{tabular}{@{}lrrrrl@{}}
\toprule\noalign{}
Group & N & Computed & Pending & Rejected & Fallback / N \\
\midrule\noalign{}
Boundary & 3 & 3 & 0 & 0 & 0/3 \\
Late arrival & 3 & 0 & 2 & 0 & 1/3 \\
Missing evidence & 2 & 0 & 1 & 0 & 1/2 \\
Precision & 2 & 2 & 0 & 0 & 0/2 \\
Net value & 2 & 1 & 0 & 1 & 0/2 \\
Invalid input & 5 & 0 & 0 & 5 & 0/5 \\
\bottomrule\noalign{}
\end{tabular}
\end{center}
\end{minipage}\par

One-kW power over 80 segments yields four kWh and 28,800 monetary minor
units. The retained half-value fixture rounds 39,500.5 to 39,501
quantity units and produces amount 28,441. A valid deduction of 30,000
from gross 28,800 gives net \(-1,200\). These cases check the registered
arithmetic, not a financial benefit.

\par\noindent\begin{minipage}{\linewidth}\raggedright
Table 6C. Reconciliation, isolation, and coverage boundaries.

\begin{center}
\begin{tabular}{@{}
  >{\raggedright\arraybackslash}p{(\linewidth - 4\tabcolsep) * \real{0.3333}}
  >{\raggedright\arraybackslash}p{(\linewidth - 4\tabcolsep) * \real{0.3333}}
  >{\raggedright\arraybackslash}p{(\linewidth - 4\tabcolsep) * \real{0.3333}}@{}}
\toprule\noalign{}
\begin{minipage}[b]{\linewidth}\raggedright
Check
\end{minipage} & \begin{minipage}[b]{\linewidth}\raggedright
Denominator
\end{minipage} & \begin{minipage}[b]{\linewidth}\raggedright
Observed result / limitation
\end{minipage} \\
\midrule\noalign{}
Independent non-blind reconciliation & 84 windows + 17 fixtures & No
numerical differences \\
Two process replays & 493 business files & Byte-identical; timing log
excluded \\
Valuation-removal projection & 95 valued outputs: 84 main + 11 fixtures
& No projection violations; 6 rejected fixtures produce no valuation
output \\
Isolated input pairs & 6 pairs & No engineering-field differences \\
Sealed specification challenge & 45 registered; 42 eligible core
comparisons & 42/42 status and monetary matches \\
Safety-red isolation pair & Not covered & Not evidence of a passed
safety test \\
Generation resources & Wall time only & 771.68 s; CPU/RSS/threads not
measured \\
\bottomrule\noalign{}
\end{tabular}
\end{center}
\end{minipage}\par

The projection-check denominator is 95, not the 101 registered
opportunities copied into the runner summary and acceptance record. Six
rejected fixtures have no filled valuation output and were not
projection-checked. This counting correction leaves the observed zero
violations unchanged and does not turn those six missing outputs into
successful checks. The paired checks vary valuation enablement, price
books, quantities, missing evidence, and locked late arrival. They
support separation of the valuation and engineering projections on those
inputs; the authorized omission of the safety-red pair remains a
coverage gap.

The sealed challenge comprises 45 registered cases, not 45
full-conformance successes. Two unconfigured-subject cases raise product
errors and one disables valuation; 42 cases have eligible core state and
monetary comparisons. Reason-code naming was not fully independent and
cannot be counted as three-way blind evidence. Nor do all quantity
fields and lock prerequisites agree: the frozen implementation has three
disclosed defects. P-1 raises an error rather than returning unsupported
for an unconfigured subject; P-2 may lock valuation before upstream
settlement is locked; P-3 omits the known quantity on a
duplicate-deduction rejection. A challenge conversion issue also
prevents an all-field quantity-conformance claim. The tested main
amounts remain unaffected because their subjects are configured and
their computed upstream inputs are already locked. These boundaries rule
out ``45/45,'' ``all fields correct,'' or ``the defects were fixed.''

\begin{figure}
\centering
\includegraphics[width=1\linewidth,height=\textheight,keepaspectratio,alt={Figure 3. Distinct evidence levels. Panels A--B are analytic independent-binomial controls; C is the measured same-input TE threshold projection with denominator 160; D retains separate task, valuation, and challenge counts. None estimates enterprise high-/low-type probabilities or causal savings.}]{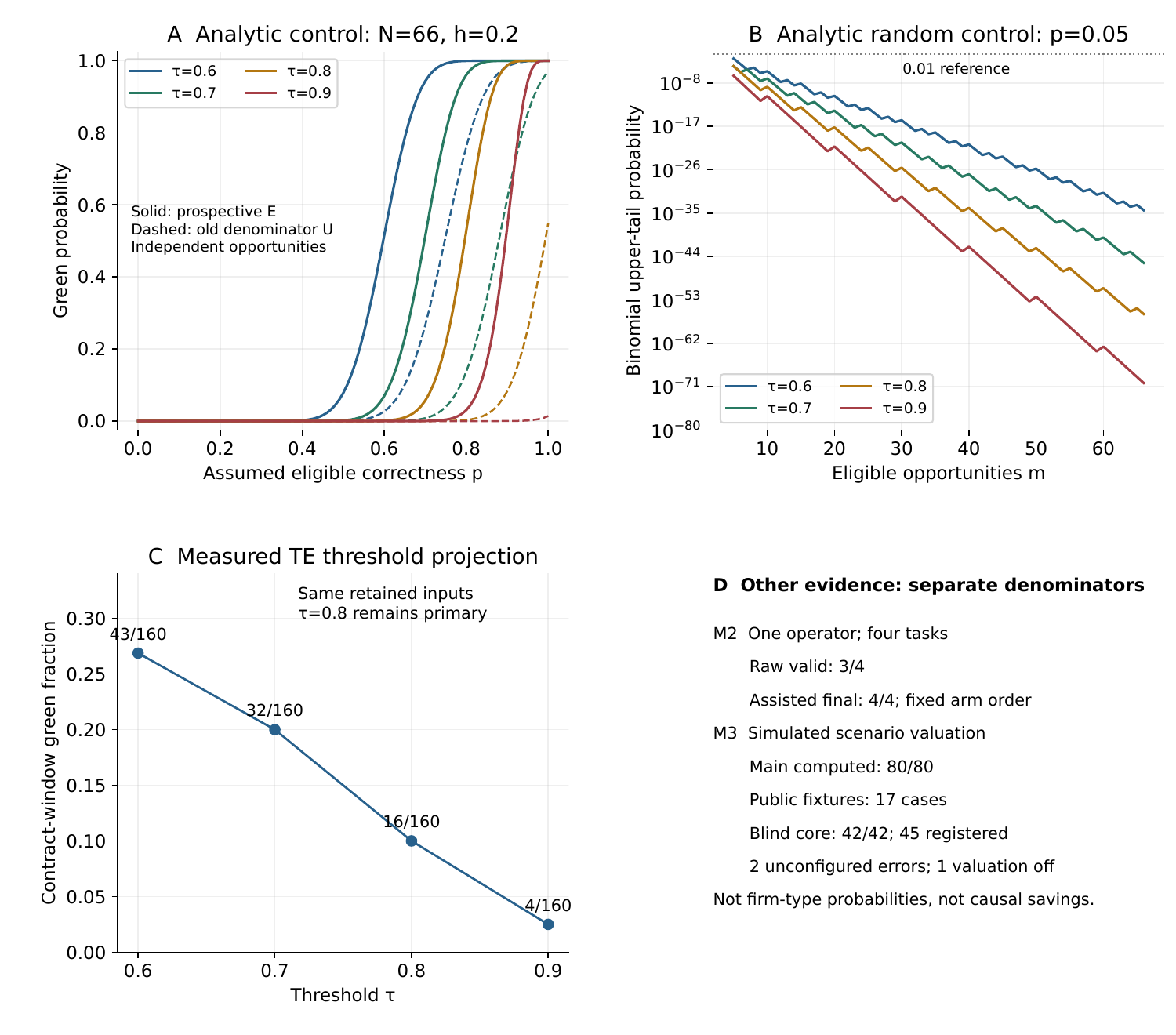}
\caption{Figure 3. Distinct evidence levels. Panels A--B are analytic
independent-binomial controls; C is the measured same-input TE threshold
projection with denominator 160; D retains separate task, valuation, and
challenge counts. None estimates enterprise high-/low-type probabilities
or causal savings.}
\end{figure}

\subsection{7. Discussion and Managerial
Implications}\label{discussion-and-managerial-implications}

The managerial contribution is a boundary map, not a claim that every
verifiable AI product should be purchased. Technical measurability
requires a defined quantity and unit. Evidentiary admissibility adds
correct identity, source semantics, eligibility, coverage, and timing.
Separation adds participation and exclusion constraints. Adoption
additionally requires beating the best feasible alternative after all
organizational costs. Moving through one boundary does not imply
movement through the next.

This perspective changes how a pilot should be contracted. The buyer and
supplier first register the external opportunity universe and
prospective exceptions. They then identify critical evidence channels,
assign custody and execution authority, and agree on the meaning of
yellow and the cutoff. They price a settlement only after fixing the
engineering rule. Finally, they compare the full cost of this
arrangement with feasible alternatives, including retaining a useful
lower-type supplier under simpler terms. Neither an existence credential
nor a green window should substitute for that comparison.

The empirical results expose rather than close several organizational
gaps. Verification scoring is fast on the registered workload, but human
audit and setup costs are not measured. Assistance reduces recorded
preparation time in one sequence, but order effects and task familiarity
prevent generalization. Financial arithmetic is reproducible, yet a
matching amount does not verify an unsupported interface, a missing lock
prerequisite, or a safety-red branch. A semantic reviewer remains
necessary for wrong-source, same-unit proposals. Automated record
keeping can make these responsibilities visible; it cannot remove them
by definition.

Responsibility requires its own evidentiary standard. A buyer can
withhold execution to avoid a bonus, while a supplier can supply advice
without evidence of action or outcome. Our exogenous-policy benchmark
does not resolve that bilateral incentive problem. Future work should
estimate the joint distribution of action execution, admissible labels,
and first-lock outcomes under an explicitly modeled cooperation game. It
should not infer cooperation from a denominator mask or infer fault from
\(g=0\).

\subsection{8. Limitations and
Reproducibility}\label{limitations-and-reproducibility}

All process quantities are simulated. M1 is a holdout protocol
evaluation with a frozen adviser, not a physical intervention trial. M2
has one author-operator involved in study design and four tasks, three
from familiar public sources, with assisted-first order. Investigator
allegiance and task familiarity limit interpretation beyond this
self-operated workflow. Its personal-research context, author-only
participation, employer-management consultation, and absence of
documented formal ethics approval or exemption are disclosed in Section
5; low apparent risk is not a formal exemption. M3 is a development
scenario-valuation batch whose engineering inputs are fixtures. None
measures factory profit, energy savings, a population of supplier types,
continuation value, or the adoption inequality's cost primitives. No
pooled binomial confidence interval or market-effect claim is warranted.

The independent audit also records governance deviations. A read-write
mount changed a reference container's ciphertext while its 129 plaintext
files remained unchanged; a superseded purported audit was replaced by a
genuinely independent audit. Valuation bundles and development caches
were stored read-only in an ignored code-repository location rather than
the specified artifact directory. A coordination session mistakenly ran
\texttt{git\ checkout} in the developer working tree, erased uncommitted
drafts, and recovered them by transcript replay before independent
source auditing. These are disclosed chain-of-custody and workflow
failures, not erased history.

The supplementary appendix contains the complete ten-item final
valuation disclosure in its original wording, proofs, the nine-key
quantity-identity preimage, exact hash domains, input inventory, and a
staged recomputation guide. The review supplement replaces
identity-bearing internal provenance with a faithful disclosure
translation; the controlled original remains available for authorized
audit. SHA-256 file hashes, semantic-content hashes, and 40-character
Git object identifiers are not interchangeable. Review materials do not
expose sealed task answers or require mounting the encrypted challenge
container. Publication of controlled data and implementation artifacts
requires separate release authorization.

\subsection{9. Conclusion}\label{conclusion}

Industrial AI performance becomes contractible only after its
opportunity set, evidence semantics, uncertainty treatment, and stopping
rule are explicit. An implementable settlement does not establish
economically desirable procurement. IVP makes these boundaries
inspectable, provides a retention-capped separation test and a
comparator-based adoption condition, and demonstrates auditable
execution on a reproducible simulation workload. The retained negative
results and known defects delimit that contribution. Enterprise adoption
remains an empirical and strategic question requiring measured costs,
credible continuation benefits, and buyer cooperation.

\subsection{Acknowledgments: Disclosure of AI
Assistance}\label{acknowledgments-disclosure-of-ai-assistance}

Codex, Claude, Cursor, and AntiGravity collectively assisted with
generating and revising code, data-processing workflows, text and
derivations (Sections 1--9), Figures 1--3, Tables 4--6, and the
supplement. Verification, audit, and independent-recomputation roles
described in this paper were also AI-assisted and are not external human
review. AI systems are not authors. The human author retains
responsibility for the research, verification, accuracy, disclosures,
and submitted content.

\subsection{References}\label{references}

\begin{enumerate}
\def\labelenumi{\arabic{enumi}.}
\tightlist
\item
  G. A. Akerlof, ``The market for `lemons': Quality uncertainty and the
  market mechanism,'' \emph{Quarterly Journal of Economics}, vol.~84,
  no. 3, pp.~488--500, 1970. doi: 10.2307/1879431.
\item
  R. M. Townsend, ``Optimal contracts and competitive markets with
  costly state verification,'' \emph{Journal of Economic Theory},
  vol.~21, no. 2, pp.~265--293, 1979. doi: 10.1016/0022-0531(79)90031-0.
\item
  G. P. Baker, ``Incentive contracts and performance measurement,''
  \emph{Journal of Political Economy}, vol.~100, no. 3, pp.~598--614,
  1992. doi: 10.1086/261831.
\item
  Y. Barzel, ``Measurement cost and the organization of markets,''
  \emph{Journal of Law and Economics}, vol.~25, no. 1, pp.~27--48, 1982.
  doi: 10.1086/467005.
\item
  R. Corrao, J. P. Flynn, and K. Sastry, ``Contractibility design,''
  NBER Working Paper 34379, Oct.~2025. doi: 10.3386/w34379.
\item
  K. Selviaridis and F. Wynstra, ``Performance-based contracting: A
  literature review and future research directions,''
  \emph{International Journal of Production Research}, vol.~53, no. 12,
  pp.~3505--3540, 2015. doi: 10.1080/00207543.2014.978031.
\item
  H. Zhou, C. de Laat, and Z. Zhao, ``Trustworthy cloud service level
  agreement enforcement with blockchain based smart contract,'' in
  \emph{Proc. IEEE CloudCom}, 2018, pp.~255--260. doi:
  10.1109/CloudCom2018.2018.00057.
\item
  J. J. Downs and E. F. Vogel, ``A plant-wide industrial process control
  problem,'' \emph{Computers \& Chemical Engineering}, vol.~17, no. 3,
  pp.~245--255, 1993. doi: 10.1016/0098-1354(93)80018-I.
\end{enumerate}

\clearpage

\section{Supplementary Appendix}\label{supplementary-appendix}

\subsection{S1. Scope, Notation, and Version
Boundaries}\label{s1.-scope-notation-and-version-boundaries}

This appendix accompanies the main manuscript, revision r6. The main
manuscript is self-contained concerning the claim grammar, interval
rule, economic conditions, empirical counts, and known product defects.
This file adds proofs, hash-domain definitions, staged reproduction, and
the complete disclosures required by the accepted M3 audit. The ten
final-audit disclosures are reproduced in a faithful English translation
without identity-bearing internal provenance.

Four different objects must not be conflated: theoretical decision value
\(V(j)\), operational buyer value \(v_\theta\), locked engineering
decision \(g\), and illustrative monetary ledger \(V_{\mathrm{fin}}\).
The eligibility count \(M_E\) is not the metric symbol \(M\) in the
claim tuple. \(U_e\) denotes unresolved eligible evidence, not the
external opportunity universe \(U\).

The formal v2 evidence batch has a new definition, light rule, and claim
identities. Earlier v1 outcomes and design-stage oracle projections are
not v2 confirmation. The v1 historical action-field issue concerned a
misreported consistency flag on an already rejected nonexecution case;
it does not establish an erroneous released payment. M1's eight holdout
seeds, M2's four document/mapping tasks, and M3's four development seeds
are separate registered components. Their denominators cannot be
combined into an overall success probability.

\subsection{S2. Retention-Capped Separation: Exact
Elimination}\label{s2.-retention-capped-separation-exact-elimination}

Assume \(r_H>r_L>0\), \(q_H>q_L\ge0\), \(a,b,\Phi,\bar B\ge0\), and
\(0\le\rho\le1\). Suppliers have risk-neutral utilities
\(a+q_\theta(b+\Phi)-r_\theta\). High-type entry is weak, low-type
exclusion is strict. The posted offer is not a complete mechanism-design
search.

For \(\rho>0\), the retention restriction is equivalent to \(a\ge kb\),
with \(k=(1-\rho)/\rho\). High-type participation and limited liability
give the other lower bounds. Thus the least allowed upfront payment at
bonus \(b\) is

\[\ell(b)=\max\{0,r_H-q_H(b+\Phi),kb\}. \tag{S1}\]

The seller/institutional set \(S_I\) is nonempty precisely when there
exists \(b\ge0\) with

\[\ell(b)\le\bar B-b,\qquad \ell(b)<r_L-q_L(b+\Phi). \tag{S2}\]

Necessity follows because every feasible \(a\) is at least \(\ell(b)\).
Conversely, choose \(a=\ell(b)\); (S2) supplies the budget and strict
exclusion, and (S1) supplies all lower bounds. Buyer participation adds
a third upper bound for the \emph{same} \(b\):

\[\ell(b)\le v_H-c_I-q_Hb. \tag{S3}\]

Separate existential choices of \(b\) for (S2) and (S3) would not
establish simultaneous feasibility. For \(\rho=0\), retained bonus is
zero; direct substitution avoids dividing by zero. For \(\rho=1\),
\(k=0\) and the maximum is still valid. No cap is asserted to be a
universal legal requirement.

Subtracting strict low-type exclusion from weak high-type participation
yields

\[ (q_H-q_L)(b+\Phi)>r_H-r_L. \tag{S4}\]

Since \(a\ge0\), exclusion also implies \(q_L(b+\Phi)<r_L\). These wedge
conditions are sufficient to make an upfront payment possible when
considering only liability, participation, and exclusion. They are not
sufficient after imposing a cash budget, retention cap, and buyer
participation.

\subsubsection{S2.1 Constructive cap
illustration}\label{s2.1-constructive-cap-illustration}

Take the common inputs of main Table 3. For cash-only separation,
subtracting supplier constraints gives \(b>60/7\). Exclusion gives
\(a<4-0.1b\), hence any feasible retained share satisfies

\[\frac{b}{a+b}>\frac{b}{4+0.9b}>\frac{30}{41}. \tag{S5}\]

The ratio on the right is increasing in \(b\). Values arbitrarily close
to \(30/41\) are feasible with participation at equality and
sufficiently small strict-exclusion slack, within the cash budget. The
lower endpoint itself is infeasible. A cap of 0.6 blocks separation
despite positive current high-type surplus \(12-10-0.5=1.5\). A cap of
0.75 admits \((a,b)=(3,9)\): high utility is 0.2, low utility is
\(-0.1\), and buyer surplus is 1.3.

At \(\rho=0.6\) and \(\Phi=5\), \((a,b)=(2.9,4.09)\) has high
participation slack 0.172, low exclusion slack 0.191, buyer slack 5.328,
budget slack 5.01, and retention slack 0.104. This is a feasible
demonstration, not a payment minimizer. Rescaling gives

\[a'=4350/1543,\quad b'=6135/1543,\quad a'+0.8b'=6. \tag{S6}\]

High participation binds at ten including \(q_H\Phi=4\); low total
receipts are \(5735/1543<4\), cash exposure is \(10485/1543<12\), and
retained share is \(409/699<0.6\). Continuation value must be realizable
and its institutional cost must be included elsewhere; algebra does not
create a free subsidy.

\subsection{S3. Minimum Payment, Adoption, and
Counterexamples}\label{s3.-minimum-payment-adoption-and-counterexamples}

\subsubsection{S3.1 Attained minimum despite strict
exclusion}\label{s3.1-attained-minimum-despite-strict-exclusion}

Assume \(S_I\) is nonempty. Let \(P_* = \max\{0,r_H-q_H\Phi\}\). High
participation implies \(a+q_Hb\ge P_*\) for every feasible offer. If
\(P_*=0\), an existing feasible offer implies \(q_L\Phi<r_L\), while
\(q_H\Phi\ge r_H\); therefore \((0,0)\) is feasible and attains zero.

If \(P_*>0\), take any feasible \((a,b)\) and set \(x=a+q_Hb>0\),
\(\lambda=P_*/x\in(0,1]\), and \((a',b')=\lambda(a,b)\). Expected
current payment becomes \(P_*\). High participation now binds, while

\[a'+q_Lb'+q_L\Phi\le a+q_Lb+q_L\Phi<r_L. \tag{S7}\]

Nonnegativity, budget, and the homogeneous retention restriction survive
scaling. Thus \(P_{\min}=P_*\) is an attained minimum, not merely an
infimum. This result concerns current expected cash, not the total
social cost of continuation benefits.

\subsubsection{S3.2 Comparator-based
adoption}\label{s3.2-comparator-based-adoption}

Let \(J_F^*\) and \(J_S^*\) be suprema over feasible fixed-fee and
conventional service-level offers under their own participation and
resource constraints. No purchase yields zero, so
\(J_0^*=\max\{0,J_F^*,J_S^*\}\ge0\). With prior \(\mu\in(0,1)\), setup
\(F_I\ge0\) paid before type discovery, and residual expected
governance/dispute cost \(d_I\ge0\) per accepted high-type purchase,

\[J_{I,\mathrm{sep}}^*=\mu(v_H-P_{\min}-c_I-d_I)-F_I. \tag{S8}\]

Consequently, strict preference for this separating family is equivalent
to \(S_I\ne\varnothing\) and

\[c_I<v_H-P_{\min}-d_I-(F_I+J_0^*)/\mu. \tag{S9}\]

This inequality also supplies positive conditional buyer surplus because
\(F_I,J_0^*,d_I\) are nonnegative. Equality gives indifference, not
strict adoption. The result does not state that IVP dominates all
mechanisms, induces a unique perfect Bayesian equilibrium, or is
profitable at the measured scoring runtime. Its primitives are not
identified by the TE results.

\subsubsection{S3.3 Screening can destroy valuable
pooling}\label{s3.3-screening-can-destroy-valuable-pooling}

Let \(\mu=1/2\), \((r_H,r_L)=(4,1)\), \((q_H,q_L)=(1,0)\),
\((v_H,v_L)=(10,8)\), \(\Phi=0\), \(\rho=1\), \(\bar B=6\), \(d=0.1\),
\(F_I=0\), and \(c_I=1\). A fixed fee of four admits both types under
weak participation and has buyer payoff \(\tfrac12(10+8)-4-0.1=4.9\).
The separating offer \((0,4)\) has buyer payoff
\(\tfrac12(10-4-1-0.1)=2.45\). An arbitrarily small positive increment
to the fixed fee removes high-type entry indifference without changing
the strict payoff ranking. Perfect classification is not a welfare or
adoption theorem when the low type still provides valuable service.

\subsubsection{S3.4 Delayed evidence can reverse type
order}\label{s3.4-delayed-evidence-can-reverse-type-order}

For an illustrative factorization only, write
\(q_\theta=z_\theta F_\theta\), where \(z_\theta\) is latent success and
\(F_\theta\) is timely admissibility conditional on success. Values
\((z_H,F_H)=(0.9,0.1)\) and \((z_L,F_L)=(0.3,1)\) produce
\(q_H=0.09<q_L=0.3\). The protocol cannot infer its screening-order
assumption from latent predictive quality. Likewise
\(q_\theta=(1-y_\theta)\widehat q_\theta\) must use \emph{all} yellow
outcomes, not label delays alone. When all windows are yellow, the
conditional quantity is unidentified, not zero by convention.

\subsection{S4. Buyer Execution Incentives and
Gating}\label{s4.-buyer-execution-incentives-and-gating}

Let an action change buyer net operational benefit by
\(\Delta v_{\mathrm{net}}\) and contractual success probability by
\(\Delta\Pr(G)\), holding the sunk upfront fee and price book fixed. The
incremental buyer payoff is

\[\Delta J_B=\Delta v_{\mathrm{net}}-b\Delta\Pr(G). \tag{S10}\]

Execution is individually rational only if this is nonnegative. For a
deterministic change from failure to success,
\(b\le v_{\mathrm{exec}}\). Including sunk \(a\) in this comparison
would be incorrect. Endogenous withholding can invalidate the
fixed-policy \(q_\theta\) used in the supplier inequalities. Prospective
eligibility and a separate attribution record prevent some accounting
errors but do not prove this buyer incentive constraint.

For a separate nested-gate observation, let an ungated binary acceptance
be \(g_0\) and let \(\widetilde A\) be an observed admissibility gate.
If \(g_1=g_0\widetilde A\), then for a specified true positive state
\(Z=1\) and true negative state \(Z=0\),

\[\alpha_1-\alpha_0=\Pr(g_0=1,\widetilde A=0\mid Z=1)\ge0,\]
\[\beta_0-\beta_1=\Pr(g_0=1,\widetilde A=0\mid Z=0)\ge0. \tag{S11}\]

False acceptance can fall while false rejection rises. Neither side is
generally zero. The observed gate can itself contain missing or
erroneous evidence; it is not an omniscient observation of physical
action. Moreover a threshold-accepted window need not have every loop
accepted. These identities therefore cannot justify earlier claims of
strict universal dominance or ``type-II error eliminated.''

\subsection{S5. Mathematical Controls and Empirical
Denominators}\label{s5.-mathematical-controls-and-empirical-denominators}

Figure 3A uses \(N=66\), prospective ineligibility \(h=1/5\), minimum
eligible count five, and the independent-binomial equations in the main
text. Figure 3B uses a synthetic uniform 20-class guesser with
\(p_0=1/20\). Both omit safety vetoes and unresolved evidence
deliberately; neither is a fitted TE model.

For \(m=5\), exact tail probabilities at \(\tau=0.6,0.7,0.8,0.9\) are
respectively \(1853/1600000\), \(3/100000\), \(3/100000\), and
\(1/3200000\). Thresholds 0.7 and 0.8 require the same integer count at
this small denominator. The KL bound is
\(\exp[-5D(0.6\Vert0.05)]\approx0.00326425\). Five is the smallest
integer meeting this \emph{uniform sufficient Chernoff guard} at all
four thresholds; it is not a precision guarantee or a population
screening error bound. Directly compute the perfect-adviser
insufficiency tail \(\Pr(M_E<5)\) rather than subtracting a rounded
acceptance probability from one.

Figure 3C reads the four secondary sensitivity rows from accepted Table
4: 43, 32, 16, and 4 out of 160. No confidence intervals pretending to
use 20 independent experiments are plotted. Figure 3D shows counts from
the accepted task summary, valuation summary, and qualified blind audit
separately. The figure source, 404-row analytic CSV, four-row measured
CSV, and arithmetic record are supplied. They are manuscript
calculations, not product-validation unit tests.

M1 timing covers 20 repeats × three scenarios × 168 IVP window scorings.
The saved main-scenario log separately contains 20 repeats × three arms
× 168 rows. The two counts both equal 10,080 but are not the same record
set. Boundary and delayed per-window outcomes were independently
recomputed; the runner retained their summary counts and lock refusals,
not the same complete per-window logging as the main scenario. T0 and
T0+ have audit/log records but no contractual light or settlement; N/A
is not a failure.

M1 adviser predictions are blind to labels; the verifier reads arrived
labels under the registered rule. Sealed label copies are consistency
evidence, not proof that verification never saw truth. Governance errata
and the principal's operator confirmation accompany acceptance. M2's
corrected audit replaces a superseded impersonated audit; ciphertext
changed after a read-write reference mount but all 129 plaintext files
were unchanged. The task timings are one-operator, assisted-first
observations, not causal labor savings. Unknown warm-up, machine
waiting, setup, unit labor price, and full audit costs cannot be
replaced with zero.

M3 public fixtures have six group-specific fallback denominators. The
display-only unmeasured subjects have \(N_{\mathrm{display}}=80\) and
\(N_{\mathrm{configured}}=0\), so their fallback denominator is not 80.
Blind comparisons cover 42 eligible core outcomes out of 45 registered
cases, not a random population sample. Quantity fields, lock
prerequisites, and diagnostic naming are excluded from any all-field
conformity claim. A shared challenge adapter also has limitations;
agreement between two calculators using that adapter does not
independently validate the adapter.

\subsection{S6. Quantity Identity, Pack Versions, and Replay
Guide}\label{s6.-quantity-identity-pack-versions-and-replay-guide}

\subsubsection{S6.1 Four-pack responsibility and byte
commitment}\label{s6.1-four-pack-responsibility-and-byte-commitment}

The formula pack \texttt{formula-m3-scenario-valuation-v1} admits only
\texttt{energy\_delta}, with quantity and monetary scales 10,000 and
per-subject half-up rounding. The cost parameter version
\texttt{m3-scenario-2026-09} binds the scenario price 7,200 and period
selection by event time. The mapping pack binds \texttt{XMEAS-20} to
\texttt{energy.electricity\_kwh}; its ID is content addressed. The
baseline template \texttt{BASE-M3-SCENARIO-VALUATION-v1} defines zero
baseline, observation period, two-hour grace, and no planted quantity
constant. Each instantiated baseline is separately hashed and binds its
own source and claim. Price variants have their own versioned packs and
do not change the main price.

All four \emph{physical file byte hashes}, the quantity rule, the
development protocol, the accepted tables and audits, and the run
summaries are measured by \texttt{shasum\ -a\ 256} in
\texttt{M4\_INPUT\_HASHES.json} and \texttt{M4\_INPUT\_HASHES.sha256}.
The audit inventory section below reproduces those measurements. Mapping
content identity is a different hash domain from mapping-file bytes. The
quantity rule's embedded content digest is not its byte digest either.
One must not strip newlines, reformat a file, or substitute an embedded
ID before comparing a byte commitment.

The additional full machine-readable byte inventory is
\texttt{M4\_M3\_CHAIN\_REMEASURED.json}, with a companion checksum list.
It remeasures 84 registered cache files, 336 upstream files, and 493
business files from each existing replay; both registered input-tree
roots match, and the two replay byte maps have no differences. It also
materializes and physically hashes the no-LF canonical preimages for all
84 main/control quantity identities, which agree with the existing
register. The two execution logs are measured separately, not silently
dropped. This is read-only provenance remeasurement and identity
recomputation, not a new product run or independent scientific audit. It
neither opens nor republishes the sealed challenge answers. Authorized
auditors can use the complete relative-path lists without printing 1,406
rows in the paper.

\subsubsection{S6.2 Exactly nine quantity-identity
keys}\label{s6.2-exactly-nine-quantity-identity-keys}

The quantity preimage is an object with exactly the following keys and
types:

{\def\LTcaptype{none} 
\begin{longtable}[]{@{}
  >{\raggedright\arraybackslash}p{(\linewidth - 2\tabcolsep) * \real{0.5000}}
  >{\raggedright\arraybackslash}p{(\linewidth - 2\tabcolsep) * \real{0.5000}}@{}}
\toprule\noalign{}
\begin{minipage}[b]{\linewidth}\raggedright
Key
\end{minipage} & \begin{minipage}[b]{\linewidth}\raggedright
Value / type
\end{minipage} \\
\midrule\noalign{}
\endhead
\bottomrule\noalign{}
\endlastfoot
\texttt{protocol\_byte\_sha256} & Raw 64-hex physical digest of the
development protocol \\
\texttt{cache\_byte\_sha256} & Raw 64-hex physical digest of this NPZ
cache file \\
\texttt{seed} & Integer seed from the registered opportunity \\
\texttt{idv} & Integer disturbance identity from that same
opportunity \\
\texttt{column} & Integer 19, zero-based XMEAS(20) column \\
\texttt{metric} & Exact string \texttt{energy\_delta} \\
\texttt{window\_start\_s} & Integer 14400 \\
\texttt{window\_end\_s} & Integer 28800 \\
\texttt{quantity\_rule\_byte\_sha256} & Raw 64-hex physical digest of
the frozen quantity rule \\
\end{longtable}
}

Serialize UTF-8 JSON with sorted keys, \texttt{ensure\_ascii=False},
separators
\texttt{(\textquotesingle{},\textquotesingle{},\ \textquotesingle{}:\textquotesingle{})},
no whitespace additions, and \textbf{no trailing LF}.

Compute the SHA-256 hexadecimal digest of those bytes. To form
\texttt{quantity\_id}, prefix that digest with \texttt{m3-q-}. The
suffix is 64 hexadecimal characters, not 40. The dispatch's ``40/64''
wording is resolved as two distinct domains: Git SHA-1 object IDs may
have 40 characters; quantity IDs use SHA-256. Price, settlement \(g\),
machine wall time, replay number, and directory path are not added to
the nine keys.

Re-reading one frozen source gives the same quantity identity.
Conversely, changing a source file does not authorize charging the same
logical opportunity twice: uniqueness also applies to
\texttt{(batch\_id,\ seed,\ idv,\ window\_start,\ window\_end,\ metric)}.
Keep the quantity-to-cache-to-row-to-tick-to-claim sidecar chain.
Sidecar provenance fields must not be injected into a closed-schema
valuation object merely for convenience.

\subsubsection{S6.3 Three distinct hash
domains}\label{s6.3-three-distinct-hash-domains}

Physical-file SHA-256 includes every byte, including a final LF if
present. Canonical identity and snapshot preimages have no final LF. A
manifest/tree-root digest requires its separately registered
relative-path ordering and serializer; hashing the manifest \emph{file}
does not produce the tree root.

The valuation snapshot hashes exactly these eleven payload keys:
\texttt{subjects}, \texttt{deductions}, \texttt{v\_fin\_minor},
\texttt{status}, \texttt{formula\_pack\_id},
\texttt{cost\_param\_version}, \texttt{mapping\_pack\_id},
\texttt{baseline\_id}, \texttt{period}, \texttt{currency}, and
\texttt{v\_fin\_scale}. Its result is prefixed \texttt{sha256:}. Do not
include \texttt{locked}, \texttt{locked\_at}, or \texttt{snapshot\_hash}
itself in the snapshot preimage. Recompute it from independently derived
amounts and statuses, not values copied from the product output.

\subsubsection{S6.4 Third-party recomputation
sequence}\label{s6.4-third-party-recomputation-sequence}

\begin{enumerate}
\def\labelenumi{\arabic{enumi}.}
\tightlist
\item
  Verify the physical byte hashes in the supplied input inventory
  against the actual artifacts. Resolve repository and external-run
  aliases only after checking access authorization. Verify the M1, M2,
  and M3 acceptance and freeze records separately; an earlier freeze
  manifest marked pending is not itself the later independent freeze
  certificate.
\item
  For M1, use the registered formal universe and masks without
  consulting predictions to change eligibility. Read labels only through
  the permitted verification channel. Independently classify
  \(K,F,U_e\), coverage and critical channels, apply the all-universe
  safety veto, then apply interval light and the first-lock rule.
  Compare eight controls separately from 160 contractual windows. Do not
  regenerate a new holdout and call it the original confirmation.
\item
  For M2, inspect all retained raw proposals and requests, score
  first-turn and final artifacts separately, and verify the null-reason
  rules for document tasks. Distinguish structural defects from
  same-unit source-semantic defects. Preserve assisted-first order and
  all missing resource fields. Do not mount the reference-answer or
  challenge containers as part of an ordinary paper build.
\item
  For M3, load each registered NPZ with \texttt{allow\_pickle=False};
  check provenance, seed/IDV, zero-based column, observation binding,
  tick grid and registered 0.002-second tolerance. Require unique
  matches to all 80 expected left ticks. Do not add the terminal sample,
  fill missing physical segments with zero, or infer shutdown merely
  from missing rows. Validate negative and nonfinite powers before
  missing-evidence handling.
\item
  Independently form micro-kW integers via
  \texttt{Decimal(str(float(x)))} and half-up rounding, sum integers,
  half-up divide by 2,000, and then half-up price at 7,200/10,000. Check
  integer types without accepting booleans or numeric strings. Bind
  quantities into separately hashed baseline instances; reproduce each
  nine-key quantity ID. Do not copy the product's quantity as the
  starting input.
\item
  Apply admissible arrival and as-of times, configured subject policies,
  unique deduction identities, missing-evidence status, and the upstream
  lock prerequisite. Compare status, quantity, amount, net, reasons,
  provenance, and locks as separate endpoints. Record P-1/P-2/P-3 and
  adapter limitations rather than redefining success to conceal them.
  Reason-code strings named only after sealing are not a presealed
  independent oracle.
\item
  Recompute snapshots independently. Remove valuation from each of the
  95 filled outputs (84 main/control windows and 11 nonrejected
  fixtures) and compare the remaining canonical engineering projection
  with the original upstream bytes. Six rejected fixtures produce no
  valuation output and are excluded from this check, not counted as
  passes. In two separate processes, compare the 493 registered business
  outputs; exclude only the specifically registered execution log, not
  arbitrary inconvenient files. Keep the six isolation pairs and omitted
  safety-red branch distinct.
\item
  Sum only the 80 main-window monetary amounts for the scenario
  portfolio and report four IDV0 controls separately. Reproduce six
  fixture-group fallback denominators; display-only unconfigured
  subjects remain N/A. Report wall time 771.68 seconds as recorded and
  all other unmeasured resources as unmeasured. Do not convert these
  scenario amounts into savings, payment, profit, or an empirical
  adoption estimate.
\end{enumerate}

No product code is run by the M4 typesetting or figure scripts.
Re-executing the frozen product or accessing encrypted answers requires
its own approved protocol. This public appendix is a mathematical and
procedural guide, not a claim that all controlled raw inputs are
publicly downloadable.

\subsubsection{S6.5 Presentation corrections and source
precedence}\label{s6.5-presentation-corrections-and-source-precedence}

The accepted Table 6 note labels Y as ``green''; the frozen protocol and
audit identify Y as yellow and \(g=0\). The paper corrects only that
prose. The Table 4 row associates the 12.137-second total with the main
scenario, while its note and run timings identify the all-scenario IVP
total. The paper uses the run-defined scope. Table 5 accepted JSON gives
assisted mapping times 1,667.96 and 2,220.65 seconds, while its
displayed Markdown truncates to 1,667.9 and 2,220.6. The main table uses
explicit decimal half-up display values 1,668.0 and 2,220.7, keeping raw
totals and differences unchanged. No accepted source file is
overwritten.

M2 accepted metadata cites the first version of its re-sign
verification, while the current file includes two later rounds and final
confirmation. The archived first version physically reproduces the cited
digest. Both versions are included separately in the input inventory; a
current-file digest is not substituted for the historical citation. The
verification record discloses reconstructed archiving after an earlier
append-without-archive lapse. This is retained provenance, not a newly
invented hash or an assertion that the archival lapse never occurred.

The runner's
\texttt{C\_panel\_controls.projection\_isolation.windows\_checked}
reports 101, and the M3 acceptance record copies ``0/101.'' This is a
summary-counting error: there are 101 registered opportunities, but only
95 filled valuation outputs, comprising 84 main/control windows plus 11
fixtures. The other six fixtures are rejected and have no filled
valuation bundle. Table 6C therefore reports zero projection violations
in 95 checked outputs, not 101; it does not reinterpret rejection as a
successful isolation check. The signed acceptance, frozen runner, and
raw summaries remain unchanged. The paper correction follows the final
manuscript audit and the retained output records.

\subsubsection{S6.6 Operator affiliation, ethics status, and AI-assisted
reference
review}\label{s6.6-operator-affiliation-ethics-status-and-ai-assisted-reference-review}

M2's sole operator is the author, who participated in study design and
conducted the tasks in a self-directed manner, electing to report their
own execution records. No external participants were recruited. Fixed
assisted-first order, prior task/system familiarity, and investigator
allegiance prevent treating these timings as evidence from independent
users. This was personal research, not an employer-commissioned or
employer-organized project, and it used no employer funding, equipment,
internal data, other resources, or colleague/customer information. The
employer permitted use of its name as the author's affiliation. The
author reports retaining advice from the employer's
technology-management staff that company ethics review was not required.
The context and consultation are author-reported facts, not an
independently verified ethics-committee determination. No formal
ethics-review approval or exemption is documented in the study records;
neither employer-management advice nor low apparent risk is represented
as a formal waiver. These circumstances are disclosed without asserting
exemption from applicable research-ethics requirements.

DeepSeek and Kimi drafted reference-answer candidates independently of
the tested Gemma proposals. A separately assigned, AI-assisted
semantic-review workflow checked the source support, followed by the
preregistered scorer and the retained 56-check agreement. Those workflow
roles are not an external human-review panel, and the model drafts alone
do not establish ground truth. Codex, Claude, Cursor, and AntiGravity
also assisted with the experimental workflow, recorded-data processing,
content, code, figures, and audit materials, as disclosed in the main
Acknowledgments. Human authors retain responsibility; no human-only
audit is claimed.

\subsection{S7. Complete Final-Audit
Disclosures}\label{s7.-complete-final-audit-disclosures}

The following translation preserves the ten disclosures' substantive
facts. It does not claim diagnostic-name independence or full-field
conformity. The internal audit's shorthand statement concerning 42
correct core outcomes must be read with the 45-case disposition and
interface limitations below.

\begin{enumerate}
\def\labelenumi{\arabic{enumi}.}
\tightlist
\item
  Non-blind reconciliation: an implementation dispatch made independent
  reference values available to the implementer. The first comparison is
  therefore independent but non-blind, not a blind oracle test.
\item
  Sealed challenge: the independent audit records question generation
  after the certified code freeze and no implementer access to
  questions. Of 45 registered cases, 42 eligible cases match sealed core
  status, amount, and net value; two unconfigured-subject cases raise
  product errors and one has valuation disabled. Grid-error naming came
  from a shared auditor-defined name; diagnostic strings are not
  three-way independent evidence.
\item
  Known frozen-version defects, accepted for disclosure rather than
  repair: P-1 errors on an unconfigured subject instead of returning
  unsupported; P-2 can lock valuation before upstream settlement is
  locked; P-3 does not retain a known quantity in the
  duplicate-deduction rejection. They do not change the Table 6 amounts
  because its subjects are configured and computed upstream cases are
  already locked. No new-version conformance claim follows.
\item
  The name \texttt{DUPLICATE\_DEDUCTION\_ID} was adjudicated after
  challenge sealing to close a naming gap already registered at sealing;
  the sealed answers were not retrospectively changed. This string is
  not an independently presealed endpoint.
\item
  A written scope reduction excludes the safety-red isolation pair from
  the registered M3 isolation check. It is not covered, not passed.
\item
  Development generation records only wall time. CPU, peak resident
  memory, start/end timestamps, thread counts, and other missing
  resources remain not measured. Simulator provenance is registered as a
  Git tree, with two byte-reproduced trajectories as corroboration; that
  limited corroboration is not a new reproduction of all 84
  trajectories.
\item
  Upstream bundles and development caches were stored read-only and
  ignored in the code repository, rather than the artifact location
  required by the addendum. This is the registered storage deviation
  L-1.
\item
  A coordination session mistakenly ran \texttt{git\ checkout} in the
  developer working tree and erased uncommitted drafts. The drafts were
  restored by transcript replay and the submitted code was independently
  audited. ``Tool-environment accident'' is not an adequate description
  of the cause.
\item
  Quantities come from TE simulation. The upstream bundles are
  structural fixtures with empty-stream projection \(g=0\), not
  diagnostic or engineering-performance measurements. The 0.72 CNY/kWh
  rate is a scenario price, not a plant tariff. Amounts are not
  payments, causal savings, revenue, or factory ledger values.
\item
  Recomputing quantity identities requires exactly the nine keys listed
  in S6.2. They identify protocol bytes, source-cache bytes, seed,
  disturbance, column, metric, window bounds, and quantity-rule bytes.
  SHA-256 identity suffixes are 64 hexadecimal characters and are not
  Git SHA-1 IDs.
\end{enumerate}

Additional endpoint qualifications: challenge conversion did not fully
translate \texttt{quantity\_\allowbreak{}provided=false}; calculations on an attached
NPZ can therefore retain a quantity where the sealed oracle records
none. With valuation disabled, the conversion does not compute a
quantity, and its output label differs from the oracle. Monetary and
status agreement in eligible cases is not all-field agreement. The blind
isolation subset has 35 filled bundles; other registered cases do not
all generate a filled bundle. Main-panel reconstruction remains
non-blind even when its independently authored arithmetic agrees.

\subsection{S8. Physical Input-Hash
Inventory}\label{s8.-physical-input-hash-inventory}

\subsubsection{S01. Formal M4 dispatch}\label{s01.-formal-m4-dispatch}

\texttt{05026d0b2b6f70573ab6e5a13f2215de5845cfa7c032e30cca416427da380d28}

\subsubsection{S02. M4 wake-up notice}\label{s02.-m4-wake-up-notice}

\texttt{2a501d3dbb1e13922cc4f81c8edd9c55f7595729e7b1c796a57fbffc6037385b}

\subsubsection{S03. Frozen plan}\label{s03.-frozen-plan}

\texttt{fee60b86fe4668f5e939cc2bf9f0ed564756f1211f07156839e8e42cabc0f301}

\subsubsection{S04. Plan approval
register}\label{s04.-plan-approval-register}

\texttt{8d0a4e5c465ef6fc12e0c0d021ebd063e9670bc4a9102fdefff91763c855c0b8}

\subsubsection{S05. Historical paper
baseline}\label{s05.-historical-paper-baseline}

\texttt{da4cd1710f96a60020f09891aaf4e88d545c77c5d1e681bbccf781257cc7ef35}

\subsubsection{S06. M1 acceptance}\label{s06.-m1-acceptance}

\texttt{a8aa77cd04656f89d5e574ace4d8caacc6f5658908e6401e8d36912fecfd9c4e}

\subsubsection{S07. Accepted M1 table}\label{s07.-accepted-m1-table}

\texttt{6692223ffc3beac29f2f629abda2309dda417b649d2a61e07cdcef9c67fe58c0}

\subsubsection{S08. M1 evidence
specification}\label{s08.-m1-evidence-specification}

\texttt{16ddc69231bd18dc453c99f42ae56d2514515904199668e329dbe40bf7d94393}

\subsubsection{S09. M1 two-caliber
ruling}\label{s09.-m1-two-caliber-ruling}

\texttt{d428971046a81d153d345b5a3144fd4796e7e7ed0608531181c47c536db1b366}

\subsubsection{S10. M1 frozen run
result}\label{s10.-m1-frozen-run-result}

\texttt{fc535a07f419190582e213a50dcd97aa5453b01254d74974409caf5a33031fd4}

\subsubsection{S11. M1 independent recomputation
audit}\label{s11.-m1-independent-recomputation-audit}

\texttt{ef0a1e5d7cec178478bad931cceca32040d19a7384457989e9d2fdef16f36cd8}

\subsubsection{S12. M2 acceptance}\label{s12.-m2-acceptance}

\texttt{2af9b8c4c3e7fb3830cd23102a1c305d3c59d928932ba3084789a0b6d3fdf715}

\subsubsection{S13. Accepted M2 table}\label{s13.-accepted-m2-table}

\texttt{6dc9ea490f53b53c7e7e4fa92386f4e1d49279211a3671261ba0d46fcc0c9e1a}

\subsubsection{S14. M2 numerical task
summary}\label{s14.-m2-numerical-task-summary}

\texttt{361b9686814f15fe107124be7711e002e4dc1c4db27ba44de399e3e9cd090035}

\subsubsection{S15. M2 independent scoring
audit}\label{s15.-m2-independent-scoring-audit}

\texttt{96a4d1119531af4ad894263cd4e896344880fa12d42607cc6eda89e02f2eb3ea}

\subsubsection{S16. M2 specification
appendix}\label{s16.-m2-specification-appendix}

\texttt{fd0e8861efdd92285750f79f941e3526c53fb730663944cb74705d3017dcc539}

\subsubsection{S17. M3 acceptance}\label{s17.-m3-acceptance}

\texttt{ed32ba33803109ebeffea8dec41288d9860c2ed3c163cfd62b25cb540d7262a7}

\subsubsection{S18. Accepted M3 table}\label{s18.-accepted-m3-table}

\texttt{bb4627fb8a7e6540c800eea8b647a446748d08c344ff82fa51b686a3d96fb454}

\subsubsection{S19. M3 final audit}\label{s19.-m3-final-audit}

\texttt{e1c0c0b9a68c7e4eef6276020ea798720825d17a6ba2a7dacf659c08a5f04b10}

\subsubsection{S20. M3 valuation
specification}\label{s20.-m3-valuation-specification}

\texttt{c69815faf2e807e7ce7b515cb1514a440c774b33d79018f5c791399a4f8858c4}

\subsubsection{S21. M3 upstream
addendum}\label{s21.-m3-upstream-addendum}

\texttt{b98222c6bf390fd1e52065cd2059c1355c0c18f975395b3863fa71c8b578b197}

\subsubsection{S22. M3 development
protocol}\label{s22.-m3-development-protocol}

\texttt{1ed9fe2ba82b6ffddebaa928539447ab4464290fec16f7c84f6817fc0f642444}

\subsubsection{S23. M3 source/input freeze
manifest}\label{s23.-m3-sourceinput-freeze-manifest}

\texttt{4631dc6f772e9effa3210d9eb2a598e4e177fe50614d1e6fe6c4208d7f8036ca}

\subsubsection{S24. Frozen product commit certificate (file SHA-256, not
Git commit
ID)}\label{s24.-frozen-product-commit-certificate-file-sha-256-not-git-commit-id}

\texttt{f5edccd34a5d4ad2a4ee3eefa5ab8612fca8e3d4251c8ca4c3870b308df8cef4}

\subsubsection{S25. M3 independent non-blind
reconciliation}\label{s25.-m3-independent-non-blind-reconciliation}

\texttt{5045c9d9399daad1e40e317826e773046ee1ec38c8030a361855aeb3df79a51b}

\subsubsection{S26. M3 qualified blind
adjudication}\label{s26.-m3-qualified-blind-adjudication}

\texttt{16dda1aba47a43480b49205b85119583533743aefb5f29684a4c064ac412225f}

\subsubsection{S27. Safety-red coverage
reduction}\label{s27.-safety-red-coverage-reduction}

\texttt{55e031b59c443bab21cc2da1b680838a47ca2744b58175330ad7da9b35667b64}

\subsubsection{S28. Post-sealing diagnostic-name
ruling}\label{s28.-post-sealing-diagnostic-name-ruling}

\texttt{e3458c26fa8cc086b63016b1a00a22ebd8346c258a9c33597c4ccb12bcacf7c9}

\subsubsection{S29. Challenge sealing commitment (no
answers)}\label{s29.-challenge-sealing-commitment-no-answers}

\texttt{ac98b1dedd3d6121341e2617c078b15e529c0fd36f551126a5dadcc7e600bdf8}

\subsubsection{S30. Quantity integration
rule}\label{s30.-quantity-integration-rule}

\texttt{8a0cb275f0ab1c65140358789df914fab36b609222bc42d2baa24d6208be924e}

\subsubsection{S31. Formula pack}\label{s31.-formula-pack}

\texttt{0325d64eba76210db1193bb8017d8126430893e8abd752c1e90507f6fb8a45a7}

\subsubsection{S32. Price parameter
pack}\label{s32.-price-parameter-pack}

\texttt{dbb6cca8dabf17ee18cc62fe540da5f02759b5eee70feabe92d4c90456043627}

\subsubsection{S33. Mapping pack}\label{s33.-mapping-pack}

\texttt{727a44320367c681a0c0c428edd65d65068e79d0e4cf0657fad6c38576474feb}

\subsubsection{S34. Baseline template}\label{s34.-baseline-template}

\texttt{3004c108a6b9fc8b537ec5afb36858a7dcd922a7087657826275f566d02468ab}

\subsubsection{S35. M3 primary numerical
summary}\label{s35.-m3-primary-numerical-summary}

\texttt{264e2b64cab6c6791f57a1d556ea43b66a075117841d503d65b72c6637a81d12}

\subsubsection{S36. M3 valuation window
records}\label{s36.-m3-valuation-window-records}

\texttt{80d860c946b0bc0e0982a58d447245b0ad0db8dc17ac85c2dd49a5d250ec75aa}

\subsubsection{S37. M3 public fixture
records}\label{s37.-m3-public-fixture-records}

\texttt{6836e6ab4271b5d500170c49387a663016010e9265dd749d15b7cb3d94462b63}

\subsubsection{S38. M3 isolation-pair
records}\label{s38.-m3-isolation-pair-records}

\texttt{f6ac033bd2b41023ee4d3885653bc437fcbb5951e9e856433de178974e468c44}

\subsubsection{S39. M3 primary business output
manifest}\label{s39.-m3-primary-business-output-manifest}

\texttt{fe071039646691d1e920174f9b3ee20eb7ebd498319fa7a080a85034268177ab}

\subsubsection{S40. M2 current re-sign verification with final
confirmation}\label{s40.-m2-current-re-sign-verification-with-final-confirmation}

\texttt{d5d2158e12ae0519d5af44f62d87a2bd7114add399c4d40e70cda67371db4241}

\subsubsection{S41. M2 archived first verification version cited by
accepted
metadata}\label{s41.-m2-archived-first-verification-version-cited-by-accepted-metadata}

\texttt{7d2eb0277be078f73ecbbae8542329afa0f55cb95da929218aa6f8ed308a892e}

\subsubsection{S42. Independent final manuscript audit requiring
revision}\label{s42.-independent-final-manuscript-audit-requiring-revision}

\texttt{84c472d3f56695ba75ae3eccf84d4d64302caad647410e10c9d4559640711e01}

\subsubsection{S43. Author-reported research context and management
consultation (not an ethics
certificate)}\label{s43.-author-reported-research-context-and-management-consultation-not-an-ethics-certificate}

\texttt{8ef1b4918d8baa031b7d65420b539ebf5323a6d40a41bddab51f089501e573a4}

The controlled output manifest records internal build and provenance
materials, not additional public download links. This preprint is not a
journal-reviewed article; internal review does not establish journal
acceptance.

\end{document}